\documentclass[10pt,twocolumn,letterpaper]{article}

\usepackage[pagenumbers]{cvpr2027/cvpr}

\definecolor{cvprblue}{rgb}{0.21,0.49,0.74}
\usepackage[pagebackref,breaklinks,colorlinks,allcolors=cvprblue]{hyperref}

\usepackage{amsmath,amsfonts,bm}
\usepackage{fontawesome5}
\usepackage{twemojis}
\usepackage{comment}
\usepackage{xspace}
\usepackage{graphicx}
\usepackage{mwe}
\usepackage{adjustbox}
\usepackage{colortbl}
\usepackage[dvipsnames]{xcolor}
\usepackage{pifont}
\usepackage{wrapfig}
\usepackage{enumitem}
\usepackage{adjustbox}
\usepackage{longtable}
\usepackage{svg}
\usepackage{makecell}
\usepackage{algorithm}
\usepackage{colortbl}
\usepackage{arydshln}
\usepackage{amssymb}
\usepackage{algpseudocode}
\usepackage{dsfont}
\usepackage{xstring}
\usepackage{tabularx}
\usepackage{booktabs}
\usepackage{siunitx}
\usepackage{multirow}
\usepackage[super]{nth}
\usepackage[framemethod=tikz]{mdframed}
\usepackage[capitalise]{cleveref}
\crefname{section}{Sec.}{Secs.}
\Crefname{section}{Sec.}{Secs.}
\crefname{subsection}{Sec.}{Secs.}
\Crefname{subsection}{Sec.}{Secs.}
\crefname{subsubsection}{Sec.}{Secs.}
\Crefname{subsubsection}{Sec.}{Secs.}
\crefname{appendix}{App.}{Apps.}
\Crefname{appendix}{App.}{Apps.}

\newif\ifdraftreview
\draftreviewtrue
\definecolor{DraftBlue}{HTML}{174EA6}
\definecolor{ReviewPurple}{HTML}{8A246F}
\definecolor{RelatedWorkGreen}{HTML}{087A3E}

\definecolor{SessionOrange}{HTML}{C2410C}

\definecolor{SessionGold}{HTML}{8F6500}

\definecolor{SessionTeal}{HTML}{0F766E}

\definecolor{SessionPink}{HTML}{BE185D}

\definecolor{AIGenViolet}{HTML}{6D28D9}
\definecolor{RankBest}{HTML}{FFFFFF}
\definecolor{RankWorst}{HTML}{828282}

\newcommand{\ourTitle}{SAM\,3D-Video: Temporally Coherent Online Object Reconstruction\xspace}
\newcommand{\ours}{SAM\,3D-V\xspace}

\usepackage{microtype}
\renewcommand{\paragraph}[1]{\noindent\textbf{#1\saveexpandmode\noexpandarg\IfEndWith{#1}{?}{}{.}\restoreexpandmode}}
\makeatletter
\DeclareRobustCommand\onedot{\futurelet\@let@token\@onedot}
\def\@onedot{\ifx\@let@token.\else.\null\fi\xspace}

\def\eg{\emph{e.g}\onedot} 
\def\ie{\emph{i.e}\onedot} 
\makeatother

\newcommand{\cothreed}{CO3D\xspace}
\newcommand{\dtc}{DTC\xspace}
\newcommand{\samthreed}{SAM\,3D\xspace}
\newcommand{\perframe}{\mbox{per-frame \samthreed}\xspace}
\newcommand{\warmonly}{\mbox{warm start}\xspace}

\newcommand{\fidx}{k}
\newcommand{\ft}{t}
\newcommand{\step}{i}
\newcommand{\nsteps}{n}
\newcommand{\stage}{s}
\newcommand{\blk}{b}

\newcommand{\img}[1]{I_{#1}}
\newcommand{\msk}[1]{M_{#1}}
\newcommand{\ptmap}[1]{X_{#1}}

\newcommand{\grid}{\mathcal{G}}
\newcommand{\cell}{x}
\newcommand{\tokset}{\mathcal{T}}
\newcommand{\tok}{T}
\newcommand{\queries}{\mathcal{Q}}
\newcommand{\occ}[1]{\mathcal{O}_{#1}}
\newcommand{\tokof}[1]{\tok(#1)}
\newcommand{\cellsof}[1]{\grid(#1)}

\newcommand{\lat}[2]{z^{#1}_{#2}}
\newcommand{\latat}[1]{z_{#1}}

\newcommand{\velfield}{u_\theta}
\newcommand{\cleanest}[1]{\hat z_1(#1)}
\newcommand{\noise}{\epsilon}

\newcommand{\query}[3]{q^{(#1)}_{#2}(#3)}
\newcommand{\proj}[1]{P_{#1}}
\newcommand{\readout}{r}
\newcommand{\rstate}{\textsc{state}\xspace}
\newcommand{\rread}{\textsc{read}\xspace}
\newcommand{\rlook}{\textsc{look}\xspace}
\newcommand{\place}{\varrho}
\newcommand{\group}{g}
\newcommand{\groups}{\mathcal{R}}

\newcommand{\vis}[2]{V_{#1}(#2)}
\newcommand{\seen}{\textsc{seen}\xspace}
\newcommand{\hidden}{\textsc{hidden}\xspace}
\newcommand{\unknown}{\textsc{unknown}\xspace}
\newcommand{\share}[2]{\sigma_{#1}(#2)}
\newcommand{\probehead}{h_\phi}
\newcommand{\pvis}[2]{\hat p_{#1}(#2)}
\newcommand{\probethr}{\eta}
\newcommand{\temp}{\gamma}
\newcommand{\vsd}{\ensuremath{\mathrm{VSD}}}

\newcommand{\alphac}[2]{\alpha_{#1}(#2)}
\newcommand{\betac}[2]{\beta_{#1}(#2)}
\newcommand{\occprob}[2]{o_{#1}(#2)}
\newcommand{\evid}[2]{e_{#1}(#2)}
\newcommand{\certain}[1]{\mathcal{S}_{#1}}

\newcommand{\holdset}[1]{\mathcal{H}_{#1}}
\newcommand{\holdt}{\tau}
\newcommand{\kcells}{m}
\newcommand{\heldlat}[1]{z^{\mathcal{H}}(#1)}
\newcommand{\sdeditw}{w}
\newcommand{\sdeditt}{t_{0}}
\newcommand{\relthresh}{\rho}

\newcommand{\ciou}{\ensuremath{\mathrm{IoU}_{\mathrm{cons}}}}
\newcommand{\fat}[1]{\ensuremath{\mathrm{F}@#1}}
\newcommand{\auc}{\ensuremath{\mathrm{AUC}}}

\newif\ifaidraft
\aidrafttrue

\def\confName{CVPR}
\def\confYear{2027}

\title{\ourTitle}

\author{Artur Jesslen \qquad Berke Ceylan \qquad Le\'on Begiristain \qquad Adam Kortylewski\\
University of Freiburg\\
{\small Project page: \url{https://genintel.github.io/SAM3D-V}}
}

\begin{document}
\twocolumn[{%
\renewcommand\twocolumn[1][]{#1}%
\maketitle
\begin{center}
    \captionsetup{type=figure}%
    \centering
    \vspace{-1.5em}
    \includegraphics[width=\linewidth]{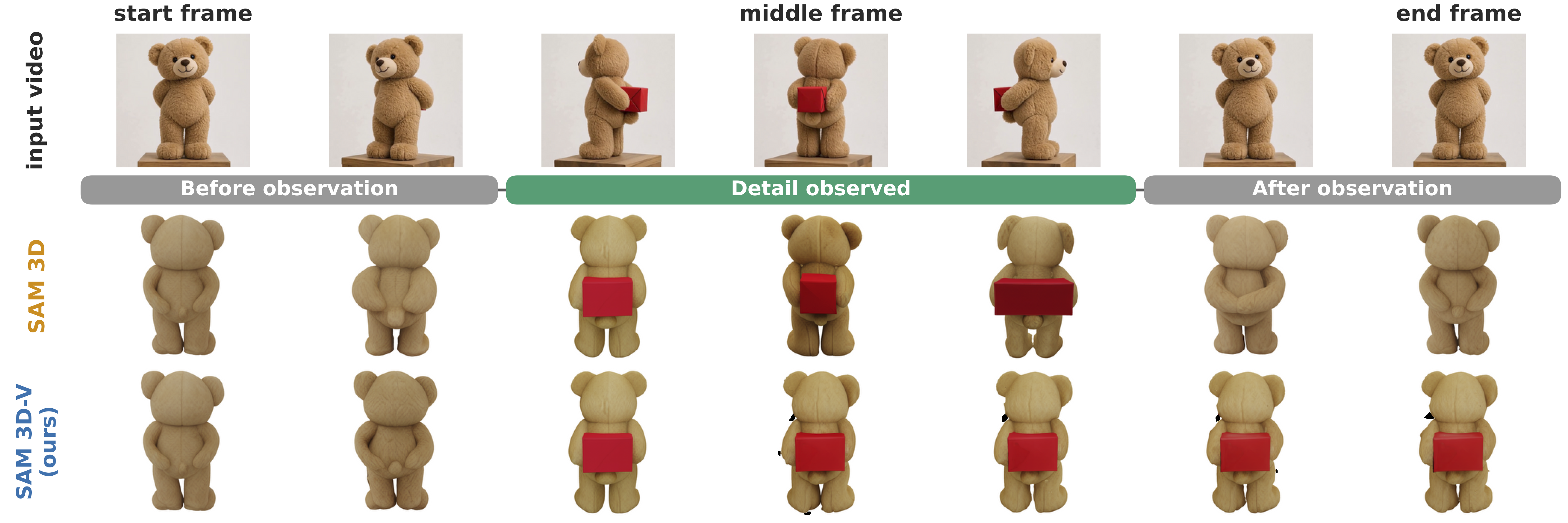}
    \caption{The camera goes around a teddy bear that hides a red gift box behind its back.
    Below each input frame, the object each method reconstructs, seen from behind. \samthreed reconstructs
    the box only while it is in view and drops it once it is not visible anymore. Even while the box is in view, its shape keeps changing from frame to frame. \ours preserves what the video has observed: after the box leaves the view, its reconstruction still holds it, with the same shape throughout.}
    \label{fig:teaser}
\end{center}%
}]

\begin{abstract}
Run frame by frame on a video, a single-image 3D generator such as \samthreed~\cite{chen2026sam3d} returns a complete object, with shape, texture and pose, in every frame, but nothing ties these objects together over time.
To restore temporal consistency, prior works commonly add external estimators, such as monocular depth models or feed-forward multi-view reconstruction models (\eg VGGT~\cite{wang2025vggt}).
We hypothesize that this machinery re-estimates externally what the generator already represents internally, since completing an object from a single view plausibly requires telling apart the surfaces it observed from those it has to generate.
We confirm this hypothesis by showing that this knowledge is \emph{linearly} decodable from \samthreed's internal representation with no additional pose input, no test-time fitting and no additional forward pass, and that it predicts visibility better than the geometric pipeline used to initially supervise it.
The architecture tells us what has to be made consistent: because pose tokens attend to shape tokens but not the reverse, stabilizing the shape is what stabilizes the pose.
Building on these two observations, we introduce \ours, which turns \samthreed into an \emph{online} video model, one that reconstructs every frame from the past frames only, by following a simple principle: what the video has already seen should be preserved, and only what remains unseen should be freely generated.
Concretely, \ours starts each frame from the previous frame's latent (\emph{warm start}) and accumulates the decoded visibility over the video; through \emph{partial forcing}, it then holds the shape tokens that this evidence marks as observed and lets all the others be generated freely.
\ours requires no fine-tuning and consumes nothing beyond what \samthreed already takes as input.
On objects with ground-truth geometry and on in-the-wild videos spanning fifty object categories, it returns objects whose shape and texture remain consistent from frame to frame and whose canonical orientation remains stable, improving accuracy over existing approaches, while additionally providing an explicit per-voxel record of what the video has observed.
\end{abstract}

\section{Introduction}
\label{sec:intro}

Single-image 3D generators have become remarkably capable.
\samthreed~\cite{chen2026sam3d}, built on the two-stage structured latent design of TRELLIS~\cite{xiang2025trellis}, takes one image, an object mask and a pointmap estimated by MoGe~\cite{wang2025moge} and returns a complete object: a first stage predicts a coarse voxel structure together with the object's pose, and a second stage fills these voxels with a latent that is decoded into a textured mesh or Gaussian splats.
Because the occluded side comes from a learned prior, a single view is enough.
However, many objects are not observed once but in video, where every frame reveals another part of them.
There, the goal is an online 4D reconstruction: at every frame, one object with one shape and one appearance that becomes more complete as more of it is observed and with a smoother pose trajectory.
Applied frame by frame, a single-image generator delivers none of this. Each frame is an independent sample of the prior, so the shape changes, the texture is redrawn, and the orientation flips.
\looseness=-1

Existing works close this gap by leveraging external estimators.
Multi-view methods fuse the denoising updates of several views and weight them per voxel by visibility ray-cast from estimated poses: MV-SAM3D~\cite{li2026mvSAM3d} uses Depth Anything~3~\cite{lin2025depthAny3}, and the cameras of this family come from calibration or from pose-free reconstructors~\cite{wang2024dust3r,wang2025vggt,lin2025depthAny3}.
Video methods~\cite{aytekin2026grasp,paliwal2026dexterous} add machinery to freeze the shape after a few keyframes and track only the pose, Stream3D~\cite{zhou2026stream3d} selects frames to fuse with an evidential memory, V2M4~\cite{chen2025v2m4} registers per-frame reconstructions, and ReconViaGen~\cite{chang2026reconviagen} trains per-view weights on rendered multi-view data.
Each of these routes adds a component outside the generator, and each inherits the errors of that component. Visibility in particular is obtained by casting rays from an estimated pose, so it is only as good as the pose, which is the least reliable quantity in this setting.
Moreover, the pose and the canonical orientation \samthreed chooses are interdependent, and estimating one externally breaks this dependence.
We propose to take the opposite route and probe the generator directly.
To turn one image into a complete object in the right pose, a model must estimate the camera pose, a canonical frame to place the object in, and which of its surfaces it observed and which it invented.
We hypothesize that, since \samthreed succeeds at this task, its internal representation must already contain this information, which makes estimating it again with a separate geometry model redundant.
This fixes a strict input budget: \ours consumes an image, an object mask and a pointmap per frame, exactly the inputs \samthreed already takes for a single image.

Two observations make this possible.
The first is about \emph{what} must be made consistent.
Per-frame generation is incoherent in geometry, texture, canonical orientation and pose, but in \samthreed pose tokens attend to shape tokens and never the reverse, so preserving the shape across frames also stabilizes the pose, while the converse does not hold.

The second observation is about \emph{which part} of the shape to preserve.
Carrying the whole latent from frame to frame, as a warm start does~\cite{litman2026lift4d}, makes no distinction between the regions the model observed and those it invented.
We therefore aim to extract per-voxel visibility from the generator itself. To this end, we derive visibility labels on real video without manual annotation, by fitting the generated shape to the pointmap and ray casting it, and use them to locate where visibility lives inside \samthreed.
Several observations support our hypothesis that \samthreed encodes visibility internally: it is \emph{linearly} decodable from the latent tokens at a few early sampling steps, so that a probe extracts knowledge the model already has rather than computing it; it is decodable in the second stage, which never receives the pointmap, so it is not a shortcut through the input geometry; and it transfers between datasets without adaptation.
Against the exact visibility of scanned objects, the probe is more accurate than a ray cast from \samthreed's own pose, and more accurate than the very labels it was trained on.
It is read during the normal sampling pass and costs no additional forward pass.

These observations lead to \ours, which follows one principle: what the video has already shown should be kept, and only what is still unseen should be generated.
Since everything later builds on the first frame, \ours first generates a few frames independently and starts from the one the others agree with most, in the spirit of a burn-in~\cite{geyer1992practical}.
From then on, every frame starts partially from the previous frame's representation instead of from pure noise, so consecutive frames stay close.
Meanwhile, the probe's visibility accumulates information about what the video has observed.
The parts of the observed shape are held during generation, and everything else is generated freely from the current frame.
We call this \emph{partial forcing}. Unlike Diffusion Forcing~\cite{chen2024diffusionforcing}, which trains a model with a separate noise level per token, it decides at test time, from the evidence gathered so far, which parts of a frozen model's output to keep.
The pose is never held, since it relies on the shape.
\ours never fine-tunes \samthreed: its only trained component is the visibility probe, trained once and offline.

We evaluate on the Digital Twin Catalog~\cite{dong2025digitaltwin}, whose scanned objects give exact geometry and exact visibility, and on in-the-wild videos of fifty categories of CO3D~\cite{co3d}.
\ours returns an object with consistent shape and texture across frames and no canonical flips.
In summary, we show that a single-image 3D generator can be extended to video without additional input, and our contributions are:
\begin{itemize}[leftmargin=*]
  \item A protocol that measures incoherence in geometry, texture, canonical orientation and pose which can be applied to all geometric representation.
  \item A probe that reads per-voxel visibility from \samthreed's own latent and generalizes across datasets.
  \item \ours, which turns \samthreed into an online, temporally consistent video reconstructor without fine-tuning or additional inputs, by explicitly tracking voxel visibility and preserving observed parts.
\end{itemize}

\section{Related Work}
\label{sec:related_work}
\paragraph{Single-image 3D generation}
Instead of distilling 2D diffusion models into a 3D representation~\cite{dreamfusion,mvdream}, recent generators denoise directly in a native 3D latent.
TRELLIS~\cite{xiang2025trellis,xiang2025trellis2} first generates a sparse voxel structure and then a latent on every active voxel, decoded into Gaussians or meshes.
Amodal3R~\cite{wu2025amodal3r} adapts it to occluded inputs, and SAM~3D~\cite{chen2026sam3d} adopts the same two stages for real images, its first stage also predicting the object's pose from the image and a MoGe pointmap~\cite{wang2025moge}.
These models also share their failure modes: every image is reconstructed in its own canonical frame, which is unstable across views, so V2M4~\cite{chen2025v2m4} has to correct flipped frames and Scene-SAM3D~\cite{zhang2026scene} reports canonical conflicts between views.
\looseness=-1

\paragraph{Multi-view and video reconstruction}
Since SAM~3D and TRELLIS denoise a latent on a 3D grid, they extend to several views without retraining: one latent is denoised under every view and the per-view updates are fused at each step~\cite{bar2023multidiffusion}.
MV-SAM3D~\cite{li2026mvSAM3d} weights every view per voxel by attention entropy and by visibility ray-cast from Depth Anything~3 poses~\cite{lin2025depthAny3}, Scene-SAM3D~\cite{zhang2026scene} fuses only up to an intermediate step, Stream3D~\cite{zhou2026stream3d} fuses frames selected by an evidential memory, and ReconViaGen~\cite{chang2026reconviagen} trains per-view weights on rendered multi-view data; cameras come from calibration or from pose-free reconstructors~\cite{wang2024dust3r,wang2025vggt,lin2025depthAny3}.
Two gaps follow: (i) ray-cast weights need accurate poses, so they inherit the errors of a second geometry model run beside the generator; (ii) attention-based weights avoid the pose but have never been validated against visibility.
On video, earlier work fits deformable or category-level models~\cite{yang2021lasr,wu2023dove,wu2023magicpony,li2024fauna,Common3D}, while recent training-free methods build on SAM~3D.
Grasp in Gaussians~\cite{aytekin2026grasp} and Do as I Do~\cite{paliwal2026dexterous} freeze the shape of a few keyframes and track only the pose, Lift4D~\cite{litman2026lift4d} warm-starts each frame from the previous latent, and V2M4~\cite{chen2025v2m4} registers per-frame reconstructions.
A frozen shape keeps whatever its keyframes hallucinated, and a warm start carries hallucinated parts along with observed ones.
All of them link frames with something computed outside the generator, such as a tracked pose, a registration or a choice of keyframes, and none of them records what each frame actually saw.
\looseness=-1

\paragraph{Holding what has been observed}
SDEdit~\cite{meng2021sdedit} starts denoising from a partially noised input to stay close to it, RePaint~\cite{lugmayr2022repaint} replaces the known region with its re-noised content at every step, and Diffusion Forcing~\cite{chen2024diffusionforcing} trains a sequence model with a separate noise level per token.
In 3D, VoxHammer~\cite{li2026voxhammer} and InpaintSLat~\cite{chung2026inpaintslat} edit or inpaint a region of the TRELLIS latent, and Instant3dit~\cite{barda2025instant3dit} inpaints multi-view images.
There, the region to keep is given by the user, or the noise levels are learned.
Deciding it from observations is the domain of occupancy mapping, which accumulates per-cell evidence and carves free space along rays~\cite{hornung2013octomap}, and of learned visibility for scene fusion~\cite{gao2023visfusion}.
\ours joins the two around a frozen model: a visibility signal read from the generator's own latents accumulates into per-cell evidence and decides, token by token, what the generator keeps.

\section{Understanding \samthreed on video}
\label{sec:analysis}

\label{sec:analysis_prelim}
\samthreed~\cite{chen2026sam3d} follows the two-stage design of TRELLIS~\cite{xiang2025trellis}.
Both stages are rectified-flow models~\cite{lipman2022flow} sampled in $\nsteps=25$ steps, from
noise at flow time $\ft=0$ to the clean latent at $\ft=1$: with $\latat{\ft}$ the state and
$\velfield$ the velocity field, a step moves $\latat{\ft'}=\latat{\ft}+(\ft'-\ft)\,\velfield(\latat{\ft},\ft)$.

Stage~1 generates $16^3$ \emph{shape tokens} $\tok\in\tokset$, and 4
\emph{pose tokens}: a rotation, a translation, a scale and a joint translation-and-scale
embedding. Its decoder turns the shape tokens into the occupied cells $\occ{\fidx}$ of a $64^3$
grid $\grid$, where each token $\tok$ covers $4^3$ cells $\cellsof{\tok}$ and each cell $\cell$
lies in one token $\tokof{\cell}$. Stage~2 generates a sparse latent on the occupied cells of a $32^3$
grid $\queries$, decoded into a mesh or Gaussian splats.
Per frame, \samthreed consumes an image $\img{\fidx}$, an object mask $\msk{\fidx}$ from
SAM~3~\cite{sam3}, and a pointmap $\ptmap{\fidx}$ from MoGe~\cite{wang2025moge}. Stage~1 is
conditioned on all three; stage~2 is only conditioned on the image and mask only.

Pose tokens attend to shape tokens, while shape tokens attend only to each other. Hence, the pose is a function of the shape within a frame.
Additionally, \emph{the pose is relative to each frame's own pointmap}: translation and scale
are predicted in $\ptmap{\fidx}$'s units, and are not comparable across frames.
The step schedules of the two stages differ; we quote flow times indices throughout, and
\cref{suppsec:flowtime} gives the conversion.

\subsection{Protocol}
\label{sec:analysis_protocol}
\paragraph{Sequences}
We report on two datasets throughout the paper, described in \cref{sec:exp_setup}: \cothreed, the
in-the-wild video we are interested in, and \dtc, the controlled dataset that supplies ground-truth geometry.
We use 500 \cothreed videos, ten from each of 50 categories, and all 105 \dtc videos. 

\paragraph{Consistency}
Neighbouring frames differ by a camera rotation of a few degrees, so a coherent reconstructor
should return nearly the same object. For geometry we measure the \emph{consecutive occupancy
agreement} $\ciou$, the 3D voxel IoU of $\occ{\fidx}$ and $\occ{\fidx+1}$ in the canonical grid. 
For texture we render the meshes of frames $\fidx$ and $\fidx+1$ without lighting from
ten fixed views of the canonical grid and compare them by PSNR~\cite{huynh2008psnr} and LPIPS~\cite{zhang2018lpips}.
For the pose, we report the \emph{rotation change}, the difference between the predicted rotations
of frames $\fidx$ and $\fidx+1$ minus the ground-truth camera rotation between them, the
\emph{scale drift} over the video, and the share of frames that are \emph{flipped}.

\paragraph{Flip detection}
Frame-by-frame pose estimators are known to turn near-symmetric objects half
around~\cite{merrill2022symmetry,zorina2024temporally}, and \samthreed is no exception~\cite{aytekin2026grasp,jesslen2026geometry}. We define a flip as a frame, or a run of frames,
whose orientation breaks the local continuity of the video and departs from a dominant state.
Continuity is tested as in optical flow: the rotation of each frame is predicted from the
rotational velocity of the frames before it at strides 1, 2, 4 and 8, and a frame whose residual
exceeds a threshold starts a new chain. Chains are grouped into states, and every frame outside the dominant state is a flip.
A flip can arise in two independent places, because \samthreed decodes the object's pose and orientation in the canonical space separately. 
When the canonical orientation is
unchanged and only the pose turned, it results in a \emph{pose jump}. 
When the canonical orientation turns alone, it is a \emph{canonical flip}. If both happen simultaneously, the projection can look continuous since they cancel each other but it would still be recorded as both a \emph{pose jump} and a \emph{canonical flip}~(\cref{suppsec:diagnostics}).
\looseness=-1

\subsection{Incoherence analysis} 
\label{sec:analysis_incoherence}
\samthreed returns a different object in each frame. \Cref{tab:incoherence} separates the failure modes into four axes. The first two concern whether the object \emph{persists}, \ie what it is and how consistent; the last two, how it is \emph{placed} in the world.

\begin{table}[t]
\vspace{-1.5em}
\centering\small
\caption{\textbf{Four axes of incoherence in \perframe.} Pose rows exclude camera motion; flips and jumps in \% of frames.}
\label{tab:incoherence}
\renewcommand{\arraystretch}{1.15}
\setlength{\tabcolsep}{2.5pt}
\begin{tabular}{@{}l l l c c@{}}
\toprule
 & Axis & Measured by & \dtc & \cothreed \\
\midrule
\multirow{3}{*}{\shortstack[l]{Object\\persistence}} & Geometry & $\ciou$\,$\uparrow$ & $0.591$ & $0.491$ \\
\cmidrule(l){2-5}
 & \multirow{2}{*}{Texture} & PSNR (dB)\,$\uparrow$ & $21.3$ & $18.8$ \\
 &  & LPIPS\,$\downarrow$ & $0.096$ & $0.146$ \\
\midrule
\multirow{4}{*}{\shortstack[l]{Object\\placement}} & Canonical orient. & canonical flips (\%)\,$\downarrow$ & $5.5$ & $1.5$ \\
\cmidrule(l){2-5}
 & \multirow{3}{*}{Pose} & pose jumps (\%)\,$\downarrow$ & $16.0$ & $10.8$ \\
 &  & rotation change ($^\circ$)\,$\downarrow$ & $24.8$ & $45.6$ \\
 &  & scale drift (\%)\,$\downarrow$ & $4.4$ & $13.3$ \\
\bottomrule
\end{tabular}
\end{table}

\paragraph{Geometry}
The consecutive occupancy agreement of \perframe is $0.59$ on \dtc and $0.49$ on \cothreed:
although neighbouring frames are a few degrees apart, about half of the occupied volume changes at
every frame.

\paragraph{Texture}
The second stage is resampled from noise at every frame, so the appearance of a surface patch is
redrawn independently even where the geometry agrees. Rendered from the same fixed views,
consecutive meshes reach a PSNR of only $21.3$\,dB on \dtc and $18.8$\,dB on \cothreed. The
difference is also perceptual and not only a matter of pixel values: their LPIPS is $0.096$ and
$0.146$, four to six times what remains once the texture is carried across frames
(\cref{tab:main}).

\paragraph{Canonical orientation}
On \dtc, $5.5\%$ of the frames are canonical flips: the extracted shape itself is flipped with respect to the rest of the video; on \cothreed, $1.5\%$. They concentrate on near-symmetric objects and vary widely per video.
\looseness=-1

\paragraph{Pose}
A further $16.0\%$ of the frames on \dtc and $10.8\%$ on \cothreed are pose jumps. Once the
camera is removed, the predicted rotation changes by $25^\circ$ per frame on \dtc and by $46^\circ$
on \cothreed, and the predicted scale drifts by $4.4\%$ and $13.3\%$. The pose
is the quantity the field most often re-estimates from outside (\cref{sec:related_work}).

\subsection{The pose follows the shape, not the reverse}
\label{sec:analysis_asymmetry}

The attention design predicts an asymmetry, and a latent intervention confirms it. We initialize
frame $\fidx+1$ from frame $\fidx$ in four ways, changing nothing else: carrying nothing, which is
per-frame generation; carrying the pose tokens only; carrying the shape tokens only; and carrying
the full latent. The first two partial carries are RePaint-style
replacements~\cite{lugmayr2022repaint} of the chosen groups, forced to the previous frame's values
while the rest denoise freely; the full carry is the SDEdit start of \cref{sec:method_init}.
\looseness=-1

\begin{table}[t]
\vspace{-1.5em}
\centering\small
\caption{\textbf{Warm start analysis} (on \dtc). Each frame starts from the previous one, carrying only the named latent groups: `None' is no warm start, \ie \perframe. Warm-starting the pose leaves shape and texture \emph{identical} while warm-starting the shape removes the canonical flips and nearly halves the pose jumps.}
\label{tab:intervention}
\renewcommand{\arraystretch}{1.12}
\setlength{\tabcolsep}{3pt}
\begin{tabular}{@{}l cc cc c c@{}}
\toprule
 & \multicolumn{2}{c}{shape} & \multicolumn{2}{c}{flips\,/\,jumps (\%)} & pose & texture \\
\cmidrule(lr){2-3}\cmidrule(lr){4-5}\cmidrule(lr){6-6}\cmidrule(lr){7-7}
Warm start & $\ciou\uparrow$ & $\fat{1}$$\uparrow$ & can.\,$\downarrow$ & pose\,$\downarrow$ & rot.\,$\downarrow$ & PSNR$\uparrow$ \\
\midrule
None & $0.591$ & $55.7$ & $5.5$ & $16.0$ & $24.8$ & $21.3$ \\
\midrule
Pose tokens & $0.591$ & $55.7$ & $4.1$ & $12.0$ & $16.5$ & $21.3$ \\
Shape tokens & $\mathbf{0.911}$ & $63.8$ & $\mathbf{0.0}$ & $8.7$ & $13.5$ & $\mathbf{23.8}$ \\
Full latent & $0.906$ & $\mathbf{64.0}$ & $\mathbf{0.0}$ & $\mathbf{7.7}$ & $\mathbf{11.1}$ & $\mathbf{23.8}$ \\
\bottomrule
\end{tabular}
\end{table}

As the architecture suggests, \cref{tab:intervention} shows that warm-starting the pose leaves the shape and texture columns \emph{identical} to per-frame generation, and even its effect on the pose is mild, reducing the pose jumps from $16.0\%$ to $12.0\%$ on \dtc.
However, warm-starting the shape raises the consecutive agreement from $0.59$ to $0.91$, removes the canonical flips completely, and nearly halves both the pose jumps ($16.0\%$ to $8.7\%$) and the frame-to-frame rotation change ($24.8^\circ$ to $13.5^\circ$). The steadier shape is also more accurate: $\fat{1}$ rises from $56\%$ to $64\%$. Warm-starting the full latent adds little on top of the shape, but slightly improves the pose further, to $7.7\%$ pose jumps. On \cothreed, the shape and canonical results follow the same trend (\cref{supptab:intervention}).
\looseness=-1

\subsection{Warm start limitations}
\label{sec:analysis_warmstart}

A \emph{warm start} begins each frame from the previous frame's latent, blended with noise and
denoised from an intermediate time as in SDEdit~\cite{meng2021sdedit} (\cref{eq:sdedit}). It is the
core idea of prior video work~\cite{litman2026lift4d}, but it has three limitations.
First, consistency alone can be manipulated: carrying too much of the previous latent ($\sdeditw=0.6$
from $\sdeditt=0$) fills $99.95\%$ of the $64^3$ cells and reaches a perfect agreement of $1.00$,
so consistency should always be reported together with accuracy.
Second, since the whole latent is carried, a surface the first frame invented propagates as firmly
as one it observed, and the sequence struggles to improve on the frame it started from.
Third, nothing records which parts of the object have been observed, which we
hypothesize is the information needed to decide what to propagate to the next frame.

\section{Method}
\label{sec:method}

\ours turns a frozen \samthreed into a video reconstructor by deciding, at every frame and for
every shape token, whether that token is \emph{preserved} or
left to denoise freely. The decision comes from inside the generator. Four components implement
it: a probe that reads per-voxel visibility out of \samthreed's own sampling states
(\cref{sec:method_probe}), an evidence record that accumulates it over the video
(\cref{sec:method_evidence}), an initialisation of every frame from the frames before it
(\cref{sec:method_init}), and partial forcing from that record
(\cref{sec:method_forcing}).

\begin{figure*}[t]
\centering
\includegraphics[width=\linewidth]{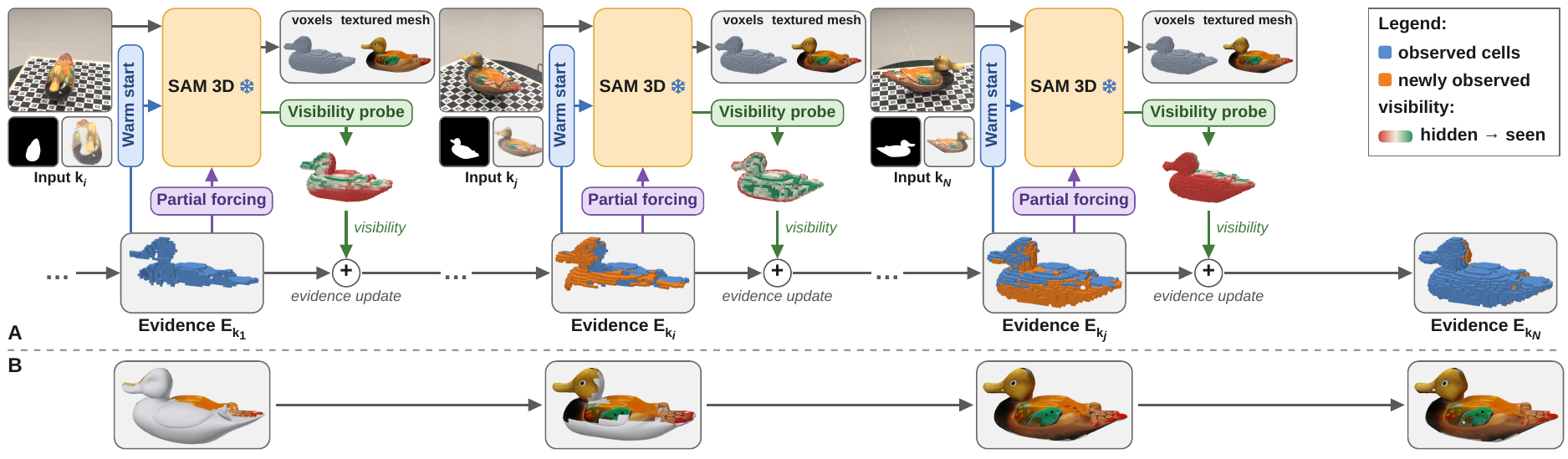}
\caption{\textbf{\ours pipeline}, shown on a subset of frames ($k_1<k_i<k_j<k_N$) for illustration. \textbf{(A)}~At each
frame the frozen \samthreed reconstructs the object from its image, mask and pointmap.
\textbf{\textcolor[HTML]{7B52AB}{Partial forcing}} holds the tokens the evidence marks as observed and,
with the \textbf{\textcolor[HTML]{3F6FB5}{warm start}}, keeps the voxels and textured mesh consistent across frames. Our
\textbf{\textcolor[HTML]{3F7D3A}{visibility probe}} reads only the model's own states, yet separates seen
from hidden cells well; its output accumulates in the evidence $E_k$ (\textcolor[HTML]{598CCC}{blue}: observed cells, \textcolor[HTML]{ED8024}{orange}: cells new at that frame).
\textbf{(B)~Texture on the seen part.} The mesh is textured where the evidence has observed it
and grey elsewhere; note how the texture fills in as the video turns around the object.}
\label{fig:pipeline}
\end{figure*}

\subsection{The visibility probe}
\label{sec:method_probe}
For every frame $\fidx$ and cell $\cell\in\occ{\fidx}$, we want to know whether the frame observed
the surface at this cell or the generator invented it, which we write
$\vis{\fidx}{\cell}\in\{\seen,\hidden,\unknown\}$.

\paragraph{Labels}
We obtain training labels on real video without manual annotation. The generated shape is
registered to the masked MoGe pointmap by feature matching followed by ICP~\cite{besl1992method},
and then ray cast from the pointmap camera: the first occupied cell along a ray is \seen, the
cells behind it are \hidden, and the cells reached only near the mask boundary are \unknown
(\cref{suppsec:labels}). On \dtc the scanned geometry replaces the pointmap, giving exact labels.

\paragraph{Probe}
\samthreed's shape tokens cross-attend to the conditioning in every block of both stages. The probe
$\probehead$ reads the queries entering that cross-attention at a small set $\groups$ of blocks
and flow times, and is trained by binary cross-entropy to predict the share
$\share{\fidx}{\tok}$ of a token's cells that are seen, followed by a temperature calibration.
Because the queries are captured by forward hooks during \samthreed's normal sampling pass, the
probe adds no forward pass and costs under one percent of frame time. Other readouts carry less
visibility than the queries, among them the attention statistics that correspond to the
visibility MV-SAM3D~\cite{li2026mvSAM3d} ray-casts from external depth; \cref{suppsec:probe}
compares them and gives the selection of $\groups$, the architecture and the training.

\paragraph{From probe to visibility}
The method relies on the stage-2 probe, which predicts one probability for each occupied query of
the $32^3$ grid, that is, for a block of $2^3$ cells. All cells of a query are marked \seen when
this probability reaches a threshold $\probethr$. We use the transformer head and apply it to a dataset it was not trained on
(\cref{tab:probe}).

\subsection{Accumulating visibility evidence}
\label{sec:method_evidence}

The probe tells what a single frame observed, whereas deciding what to hold requires knowing what
the video as a whole has already seen. We therefore keep an \emph{evidence record} that
accumulates, for every cell of the grid, the observations made by the frames so far. \samthreed
always predicts a complete shape, and the probe marks which of its regions the frame actually saw.
Every cell of such a region is therefore observed, either as \emph{occupied}, if the surface
passes through it, or as \emph{free}, if the frame leaves it empty. Free observations matter as
much as occupied ones, since they are what allows a later frame to remove surface that an earlier
frame invented while that region was hidden from it. Together with the previous latent, this
record is the only state carried across frames.

\paragraph{The record}
For every cell, the record $E_{\fidx}=(\alpha_{\fidx},\beta_{\fidx})$ keeps the number of frames that observed it occupied,
$\alphac{\fidx}{\cell}$, and the number that observed it free, $\betac{\fidx}{\cell}$. After frame
$\fidx$,
\begin{align}
\alphac{\fidx}{\cell} &= \min\!\big(\alphac{\fidx-1}{\cell} + [\cell \text{ occupied at } \fidx],\; c_{\max}\big),\\
\betac{\fidx}{\cell} &= \min\!\big(\betac{\fidx-1}{\cell} + [\cell \text{ free at } \fidx],\; c_{\max}\big),
\end{align}
where the cap $c_{\max}=8$ ensures that late frames can still overturn early ones. A cell is
\emph{certain} when it was observed occupied more often than free,
\begin{equation}
\certain{\fidx}=\{\cell:\ \alphac{\fidx}{\cell}>\betac{\fidx}{\cell}\},
\label{eq:certain}
\end{equation}
and it leaves this set as soon as the two counts tie, so that the record can shrink as well as
grow.

\paragraph{Degenerate frames}
Occasionally \samthreed returns a degenerate frame, in which the object is re-normalised to another
size or place in the grid, and whose evidence would therefore be written to the wrong cells. We
detect such a frame by an occupancy IoU below $0.5$ with the last \emph{accepted} frame, that is,
the last frame that passed this test. A degenerate frame is still returned, but it neither updates
the record nor serves as the start of the next frame.
\looseness=-1

\subsection{Initialisation}
\label{sec:method_init}

\paragraph{Burn-in}
Everything that follows builds on the first frame, whose latent starts the next frame and whose
seen cells open the record. A single draw of \samthreed is noisy, and an outlier first
frame, flipped or badly proportioned, is difficult to recover from in the frames that follow, a
sensitivity to the first frame that Lift4D~\cite{litman2026lift4d} also reports as a limitation.
We therefore generate the first $B=5$ frames independently and start from their medoid under occupancy IoU,

\begin{equation}
a=\arg\max_{i\le B}\textstyle\sum_{j\le B,\,j\ne i}
\mathrm{IoU}(\occ{i},\occ{j}),
\label{eq:anchor}
\end{equation}

which we call the \emph{anchor}, and this phase the \emph{burn-in}. Since these are ordinary \samthreed frames, the burn-in adds no
computation.

\paragraph{Warm start}
Every later frame is initialised from the last accepted frame rather than from noise, in the manner
of SDEdit~\cite{meng2021sdedit}. The previous frame intervenes \textbf{only at the first sampling
step}: it starts at flow time $\sdeditt$ from the previous clean latent noised to that time,
\begin{equation}
\latat{\sdeditt} = (1-\sdeditw)\,\noise + \sdeditw\,\lat{}{\fidx-1},
\qquad \noise\sim\mathcal{N}(0,I),
\label{eq:sdedit}
\end{equation}
after which every token denoises freely to $\ft=1$. The blend applies to every latent group, shape
and pose alike, and with $\sdeditw=\sdeditt=0.2$ it coincides with the rectified-flow noising the
model was trained on. Because four fifths of the start is fresh noise, it guides the frame without
constraining it.

\subsection{Partial forcing}
\label{sec:method_forcing}

\paragraph{Holding}
The warm start treats every token alike, whereas the hold separates what was observed from what
was invented. A token is held as soon as one of its cells is certain (\cref{eq:certain}),
at the clean latent $\heldlat{\tok}$ it had at that moment. Following
RePaint~\cite{lugmayr2022repaint}, \textbf{every sampling step} then replaces the held tokens by this
latent re-noised to the current flow time,
\looseness=-1
\begin{equation}
\latat{\ft}(\tok) \leftarrow (1-\ft)\,\noise(\tok)+\ft\,\heldlat{\tok}
\label{eq:hold}
\end{equation}
for every held token \tok \xspace while the other tokens denoise freely and see the held ones through self-attention. Only shape
tokens are held, since the pose tokens attend to the held shape and follow it
(\cref{sec:analysis_asymmetry}), and the same replacement is applied in stage~2 to the features of
the certain cells, so that texture is carried across frames on the same evidence as geometry.
\looseness=-1

\paragraph{Release}
Since holding can lock in an early error, a held token must also be able to leave. At every frame
we compare the model's own estimate of a held token's clean latent with the latent
$\heldlat{\tok}$ it is held at, and a token whose residual stays above a robust bound for three
consecutive frames is released and kept out of the hold for the next three. The test only reuses
quantities of the forced run, so it comes for free.

\paragraph{Final output}
The final object is the reconstruction of the last frame. Warm-started and partially
forced on the evidence of the whole video, it is the most complete representation we have: what
was observed is held, and what no frame has seen is inferred by this last forward pass. Unlike
other methods, \ours also returns the evidence map, which shows which part of the object has
been seen.

\section{Experiments}
\label{sec:exp}

\subsection{Setup}
\label{sec:exp_setup}

\paragraph{Data}
\cothreed~\cite{co3d} is the setting we care about: hand-held video of everyday objects, with the
pointmap and mask estimated per frame and all the failure modes of in-the-wild capture. We take
ten videos from each of 50 categories, 500 videos, randomly selected. 
Its reference geometry is a multi-view stereo cloud that covers the
observed side only, so accuracy on \cothreed ranks methods against each other and is not an
absolute error. The Digital Twin Catalog~\cite{dong2025digitaltwin} (\dtc) is our \emph{control} dataset:
each object has been scanned, so the true surface, the true camera and therefore the true
per-voxel visibility are known exactly. We use all 105 videos of its first camera ring, 59 objects
of 22 categories, for the measurements that \cothreed cannot support, \ie whether the probe predicts
\emph{true} visibility rather than agreement with its own teacher, and accuracy over the whole
object including the side the camera never saw. \Cref{suppsec:protocols} gives more details.

\paragraph{Measurement}
Every method is measured from its saved outputs by the same code and on the same frames, and
nothing is fitted or repaired per frame: there is no per-frame optimization, and no turn, flip or
change of grid of any method is undone. Consistency and flips are measured as defined in
\cref{sec:analysis_protocol}. For \emph{shape accuracy}, each video receives a single rigid
placement onto the reference geometry, under which we report the F-score at a tolerance of one
cell, $\fat{1}$, in percent, and the Chamfer distance in cells, over the whole scanned surface on \dtc and over
the reference cloud on \cothreed. \emph{Texture accuracy} renders each mesh into the true camera
of every frame and compares it with the photograph inside the mask, by PSNR and LPIPS.

\subsection{Visibility probe}
\label{sec:exp_probe}
The probes are trained on ten randomly sampled frames per video, and the reconstruction
experiments of \cref{sec:exp_main} use a probe that never saw the evaluated dataset: the probe
trained on \dtc is used on \cothreed, and vice versa. \Cref{suppsec:probe} gives more details about the probe: where it reads, its
architecture, its training and a three-fold cross-validation.

\Cref{tab:probe} compares the sources of visibility by the area under the ROC curve (\auc{})
separating seen from hidden tokens, against our pseudo-labels on both datasets and against the
ground-truth visibility of the scanned \dtc objects. The pseudo-labels turn out to be a reliable
reference: against the ground truth they reach $0.88$, well above the $0.71$ of a ray cast from
\samthreed's own pose, which is what allows us to rely on them on \cothreed, where no ground truth
exists. Measured against these labels, a linear probe already reaches $0.96$ to $0.97$, on par
with a transformer, so that visibility is readily accessible in the latent tokens rather than
computed by the probe. The probe also transfers across datasets, since it loses at most $0.01$
when applied without adaptation to the dataset it was not trained on, and even the linear probe
trained on \cothreed ends up closer to the \dtc ground truth ($0.895$) than the pseudo-labels it
learned from ($0.883$).

\begin{table}[t]
\centering\small
\caption{\textbf{Visibility from \samthreed's latent tokens.} \auc{} separating seen from hidden tokens against our pseudo-labels (\dtc + \cothreed) and against the ground-truth (GT) visibility (\dtc).}
\label{tab:probe}
\renewcommand{\arraystretch}{1.1}
\setlength{\tabcolsep}{4pt}
\begin{tabular}{@{}l l c cc@{}}
\toprule
 & & \cothreed & \multicolumn{2}{c}{\dtc} \\
\cmidrule(lr){3-3}\cmidrule(l){4-5}
Method & Trained on & pseudo & pseudo & GT \\
\midrule
own-pose + ray cast & -- & $0.784$ & $0.722$ & $0.714$ \\
pseudo-annotion & -- & ref. & ref. & $0.883$ \\
\midrule
probe, linear & \cothreed & $0.971$ & $0.965$ & $0.895$ \\
probe, transformer & \cothreed & $\mathbf{0.973}$ & $\mathbf{0.973}$ & $0.902$ \\
probe, linear & \dtc & $0.964$ & $0.971$ & $0.907$ \\
probe, transformer & \dtc & $0.965$ & $\mathbf{0.973}$ & $\mathbf{0.923}$ \\
\bottomrule
\end{tabular}
\end{table}

\subsection{Consistency and accuracy}
\label{sec:exp_main}

\Cref{tab:baselines} measures consistency in the wild, on \cothreed, and accuracy on \dtc, where the
scanned geometry gives the ground truth. We first compare \ours with \perframe and with the prior of
Lift4D~\cite{litman2026lift4d}, which is equivalent to the warm start defined in
\cref{eq:sdedit}. The methods that return a single object for the whole video have
no consecutive frames to compare, so their consistency is not defined (N/A).
\looseness=-1

\begin{table*}[t]
\centering\small
\providecommand{\na}{{\color{gray}\scriptsize N/A}}
\caption{\textbf{Consistency over the video and accuracy of the reconstruction.} Consistency is measured in the wild on \cothreed; accuracy on \dtc, which provide groundtruth. 
\textsc{Online} refers to using only past frames.
Additional inputs: \emph{cameras} and \emph{depth} from an external multi-view reconstructor, \emph{training} on multi-view data, and test-time optimisation (\emph{optim.}).
Time: mean s/frame. \emph{Consistency}, between consecutive frames, uses the metrics of \cref{sec:analysis}; \emph{accuracy} those of \cref{sec:exp_setup}, for one object per \emph{video} or as mean $\pm$ within-video standard deviation over every \emph{frame} or \emph{chunk} (\emph{eval.}).
\samthreed, \emph{oracle} is an upper-bound for our method  (best-performing frame selected with the groundtruth).
Lift4D's single-view prior ($^\ddagger$) is an online baseline; its full pipeline ($^\S$) is offline, as it optimises one object over the whole video with depth estimated jointly over all frames and a novel-view diffusion model ($^\ast$); see \cref{suppsec:lift4d}.
Stream3D ($^\diamond$) outputs one object per chunk of 8 frames: its consistency compares consecutive chunks, is not directly comparable with per-frame rows and is excluded from bold ranking; flips cannot be measured at that spacing. Best per category in bold.}
\label{tab:baselines}\label{tab:main}
\renewcommand{\arraystretch}{1.12}
\setlength{\tabcolsep}{3pt}
\resizebox{\linewidth}{!}{%
\begin{tabular}{@{\hspace{2pt}}c@{\hspace{10pt}} l l l cccc c c cc cc cc cc cc@{}}
\toprule
 & & & &&&& & & \multicolumn{7}{c}{\textsc{Consistency} (\cothreed)} & \multicolumn{4}{c}{\textsc{Accuracy} (\dtc)} \\
\cmidrule(lr){10-16}\cmidrule(l){17-20}
 & & & & \multicolumn{4}{c}{Additional inputs} & time & shape & \multicolumn{2}{c}{texture} & \multicolumn{2}{c}{flips\,/\,jumps (\%)} & \multicolumn{2}{c}{pose} & \multicolumn{2}{c}{shape} & \multicolumn{2}{c}{texture} \\
\cmidrule(lr){5-8}\cmidrule(lr){9-9}\cmidrule(lr){10-10}\cmidrule(lr){11-12}\cmidrule(lr){13-14}\cmidrule(lr){15-16}\cmidrule(lr){17-18}\cmidrule(l){19-20}
 & Method & eval. & generator & cameras & depth & training & optim. & (s/frame) & $\ciou\uparrow$ & PSNR$\uparrow$ & LPIPS$\downarrow$ & can.\,$\downarrow$ & pose\,$\downarrow$ & rot.\,$\downarrow$ & scale\,$\downarrow$ & $\fat{1}$$\uparrow$ & CD$\downarrow$ & PSNR$\uparrow$ & LPIPS$\downarrow$ \\
\midrule
\multirow{4}{*}{\rotatebox[origin=c]{90}{ \textsc{Offline}}} & MV-SAM3D~\cite{li2026mvSAM3d} & video & SAM\,3D & \checkmark & \checkmark &  &  & $22.0$ & \na & \na & \na & \na & \na & \na & \na & $70.6$ & $0.97$ & $15.3$ & $0.166$ \\
 & V2M4~\cite{chen2025v2m4} & video & TRELLIS & \checkmark &  &  & \checkmark & $223.0$ & \na & \na & \na & \na & \na & \na & \na & $65.0$ & $1.17$ & $16.8$ & $0.169$ \\
 & Lift4D~\cite{litman2026lift4d}$^\S$ & video & SAM\,3D &  & \checkmark & \checkmark$^\ast$ & \checkmark & $222.0$ & \na & \na & \na & \na & \na & \na & \na & $63.7$ & $1.25$ & $\mathbf{18.0}$ & $0.157$ \\
 & ReconViaGen~\cite{chang2026reconviagen} & video & TRELLIS & \checkmark &  & \checkmark & \checkmark & $5.1$ & \na & \na & \na & \na & \na & \na & \na & $\mathbf{73.8}$ & $\mathbf{0.93}$ & $17.0$ & $\mathbf{0.122}$ \\
\midrule
 & \samthreed, oracle & video & SAM\,3D &  &  &  &  & $8.4$ & \na & \na & \na & \na & \na & \na & \na & $76.3$ & $0.85$ & $15.0$ & $0.180$ \\
\midrule
 \multirow{4}{*}{\rotatebox[origin=c]{90}{ \textsc{Online}}} &  \samthreed & frame & SAM\,3D &  &  &  &  & $8.4$ & $0.491$ & $18.8$ & $0.146$ & $1.5$ & $10.8$ & $45.6$ & $13.3$ & $55.7{\scriptstyle\pm11.6}$ & $1.59{\scriptstyle\pm0.71}$ & $14.4{\scriptstyle\pm1.0}$ & $0.203{\scriptstyle\pm0.032}$ \\
 & Lift4D's prior~\cite{litman2026lift4d}$^\ddagger$ & frame & SAM\,3D &  &  &  &  & $6.6$ & $0.922$ & $21.8$ & $0.091$ & $\mathbf{0.0}$ & $9.9$ & $29.1$ & $\mathbf{11.8}$ & $64.0{\scriptstyle\pm1.9}$ & $1.22{\scriptstyle\pm0.05}$ & $14.8{\scriptstyle\pm0.8}$ & $0.189{\scriptstyle\pm0.019}$ \\
 & Stream3D~\cite{zhou2026stream3d}$^\diamond$ & chunk & SAM\,3D & \checkmark & \checkmark &  &  &  \textcolor{gray}{$22.0$} &  \textcolor{gray}{$0.786$} &  \textcolor{gray}{$26.8$} &  \textcolor{gray}{$0.072$} & \na & \na &  \textcolor{gray}{$18.9$} &  \textcolor{gray}{$5.0$} & {$62.5{\scriptstyle\pm6.8}$} & {$1.46{\scriptstyle\pm0.53}$} & {$14.7{\scriptstyle\pm0.6}$} & {$0.187{\scriptstyle\pm0.017}$} \\
 & \ours & frame & SAM\,3D &  &  &  &  & $6.0$ & $\mathbf{0.991}$ & $\mathbf{29.9}$ & $\mathbf{0.025}$ & $\mathbf{0.0}$ & $\mathbf{9.7}$ & $\mathbf{28.5}$ & $\mathbf{11.8}$ & $\mathbf{67.2{\scriptstyle\pm0.5}}$ & $\mathbf{1.05{\scriptstyle\pm0.01}}$ & $\mathbf{15.0{\scriptstyle\pm0.2}}$ & $\mathbf{0.179{\scriptstyle\pm0.007}}$ \\
\bottomrule
\end{tabular}}
\end{table*}

Compared with \perframe, \ours makes the reconstruction consistent over the video: the
consecutive agreement rises from $0.49$ to $0.99$, texture consistency from $18.8$ to
$29.9$\,dB, and the canonical flips disappear. The pose becomes steadier as well although it is
never held, the frame-to-frame rotation change falling from $45.6^\circ$ to $28.5^\circ$, and the
consistent object is also the more accurate one (\cref{supptab:main_full}). Pose jumps, in
contrast, stay close to $10\%$ of frames.

The warm start already recovers most of the accuracy and of the pose stability, because the pose
follows once the shape is carried (\cref{sec:analysis_asymmetry}). What partial forcing adds lies
in the object itself: the consecutive agreement rises from $0.922$ to $0.991$ and texture
consistency by $8$\,dB, from $21.8$ to $29.9$, while the pose remains level and the accuracy
improves as well (\cref{supptab:main_full}). Pose jumps remain the main open problem in the wild. Consistency on \dtc, per-frame accuracy and per-category results are in
\cref{suppsec:categories}.

\subsection{Comparison with other extensions}
\label{sec:exp_baselines}

The comparison above is restricted to methods that are comparable in how they generate, that is, which
reconstruct the object as the video advances from the inputs of a single-image generator. We also
wanted to situate the quality of our object with respect to methods that work offline and rely on
external information to produce a single shape for the whole video. The upper block of
\cref{tab:baselines} lists them together with what each one adds. Offline methods are scored on their single object they output, online methods on every frame's object (column \emph{eval.}).

Among the methods without additional input, \ours yields a more accurate object than Lift4D~\cite{litman2026lift4d} ($\fat{1}$ of $67.2\%$ against $64.0\%$). It also surpasses
Stream3D ($62.5\%$), the only other online method, in both shape and texture, although Stream3D relies on
external cameras and depth, and it is among the fastest, requiring about six seconds
per frame against $22$ for the methods that run Depth Anything~3 and over $220$
for V2M4. MV-SAM3D and ReconViaGen are more accurate, as expected since they gather every view at once through an external reconstructor, ReconViaGen being moreover trained for this setting. \ours thus reaches the accuracy of an online method that uses external geometry without
additional input. It also outputs a per-frame reconstruction and an evidence record.

The standard deviation within a video shows how stable the reconstruction is. For \perframe,
$\fat{1}$ varies by $11.6$ points from one frame of a video to another, so that the quality of the
object depends on the frame it is taken from. For \ours it varies by $0.5$ points, $23$ times
less, and the Chamfer distance and the texture follow ($0.71$ to $0.01$ cells and $1.0$ to
$0.2$\,dB). The warm start of Lift4D and the chunks of Stream3D stay in between ($1.9$ and $6.8$
points). Our representation is thus much more stable over the video: every frame gives
nearly the same object.

\subsection{Ablations}
\label{sec:exp_ablation}

\Cref{tab:ablation} builds the method one component at a time, starting from \perframe, and \cref{tab:intervention} complements it by ablating what is carried across frames. We report results on \cothreed; the same ablation on \dtc is in \cref{supptab:ablation_dtc}.

\begin{table}[t]
\centering\small
\caption{\textbf{Ablation} on \cothreed (250 videos, five per category). \textsc{Architecture} adds the components one at a time; \textsc{Visibility source} keeps the full method and swaps the source of visibility, including random tokens. Values are means over the frames. $\fat{1}$ is measured on the observed surface; pose jumps in \% of frames; rot.\ is the rotation change; tex.\ is the texture consistency PSNR.}\looseness=-1
\label{tab:ablation}
\renewcommand{\arraystretch}{1.1}
\setlength{\tabcolsep}{3pt}
\resizebox{\linewidth}{!}{%
\begin{tabular}{@{\hspace{2pt}}c@{\hspace{7pt}} l ccccc@{}}
\toprule
 & & $\ciou\uparrow$ & $\fat{1}$$\uparrow$ & jumps$\,\downarrow$ & rot.\,$\downarrow$ & tex.$\,\uparrow$ \\
\midrule
\multirow{5}{*}{\rotatebox[origin=c]{90}{\footnotesize \textsc{Architecture}}} & \samthreed & $0.482$ & $44.4$ & $10.4$ & $45.8$ & $18.8$ \\
 & \quad + warm start & $0.921$ & $50.2$ & $10.0$ & $29.1$ & $21.9$ \\
 & \quad + partial forcing& $0.983$ & $52.2$ & $12.0$ & $37.8$ & $\mathbf{33.9}$ \\
 & + warm start \& partial forcing & $\mathbf{0.992}$ & $52.6$ & $10.4$ & $29.8$ & $30.2$ \\
 & + burn-in (\ours) & $0.991$ & $\mathbf{53.1}$ & $\mathbf{9.6}$ & $\mathbf{28.1}$ & $29.9$ \\
\midrule
\multirow{4}{*}{\rotatebox[origin=c]{90}{\footnotesize \shortstack{\textsc{Visibility}\\\textsc{source}}}} & random tokens & $0.986$ & $52.2$  & $9.9$ & $28.8$ & $28.0$ \\ 
 & \samthreed pose and ray cast & $0.989$ & $52.6$ & $\mathbf{9.0}$ & $28.7$ & $28.4$ \\
 & pseudo-labels and ray cast & $\mathbf{0.992}$ & $53.0$ & $9.5$ & $\mathbf{28.0}$ & $29.8$ \\
 & probe (\ours) & $0.991$ & $\mathbf{53.1}$ & $9.6$ & $\mathbf{28.0}$ & $\mathbf{29.9}$ \\
\bottomrule
\end{tabular}}
\end{table}

The partial hold and the warm start turn out to be complementary. The hold alone, started from
noise, already makes the object consistent, with a consecutive agreement of $0.98$, but it leaves
the pose unsteady, with a frame-to-frame rotation change of $37.8^\circ$ against $29.1^\circ$ for
the warm start, because the free tokens and the pose tokens keep no memory of the previous frame.
Conversely, the warm start alone steadies the pose but lets the shape drift. Combining them gives
the agreement of the hold ($0.99$), the pose stability of the warm start ($29.8^\circ$), and an
accuracy above either ($\fat{1}$ of $52.6\%$, against $52.2\%$ and $50.2\%$). The burn-in then raises
$\fat{1}$ to $53.1\%$, the highest of the table, which shows how much the frame the object starts
from matters.

The lower part of \cref{tab:ablation} replaces the source of visibility. \emph{Random tokens} holds every token with probability one half, drawn again at every frame
(\cref{suppsec:forcing}). Holding by itself is what brings consistency, since even random tokens
reach a consecutive agreement of $0.986$, against $0.991$ for the probe, whereas visibility decides
which tokens are worth holding, which shows in the accuracy: $\fat{1}$ drops by $0.9$ points with
random tokens. This gap is largest on objects with distinct sides (remote $+3.2$, keyboard $+3.1$
and couch $+2.4$ points for the probe) and vanishes on rotationally
symmetric ones (vase, cup and wineglass, within $\pm0.4$), whose unobserved side resembles the
observed one.

\section{Conclusion}
\label{sec:conclusion}

Applied frame by frame, \samthreed is incoherent: consecutive frames share only about half of
their occupied volume, the texture is redrawn, the canonical orientation flips and the pose is
unstable. Yet the generator already holds what is needed to extend it to video. Per-voxel
visibility can be decoded from its sampling states at no extra forward pass, more accurately than
the geometric pipeline that supervised the probe, and since its pose tokens follow its shape
tokens, stabilizing the shape steadies both. \ours builds on these two observations: it
warm-starts each frame from the previous one, accumulates the decoded visibility in a per-voxel
record, and holds only the tokens this record marks as observed. With the generator frozen and
without additional input, shape and texture become consistent across frames, the canonical
orientation stops flipping, and the reconstruction is more accurate than per-frame generation and
a warm start, matching online pipelines that rely on external estimators. We expect the same
route to apply to other quantities currently estimated outside the generator.

\newpage
\subsection*{LLM Usage Statement}
We used large language models (LLMs), more particularly Claude Code, in a limited capacity to assist with the writing of this paper and the design of parts of the code. Specifically, LLMs were employed only to (i) improve sentence clarity and conciseness, (ii) condense overly lengthy paragraphs, and (iii) provide coding assistance for implementation design. All technical contributions — including the method design, experimental setup, results, analyses, and final implementation decisions — are entirely our own work.

\section*{Acknowledgments}
We thank Leonhard Sommer for insightful discussions, and in particular for pointing us to the \dtc dataset.
Adam Kortylewski acknowledges support via his Emmy Noether Research Group funded by the German Research Foundation (DFG) under grant number 468670075.
This research was funded by the Deutsche Forschungsgemeinschaft (DFG, German Research Foundation) under grant number 539134284, through EFRE (FEIH\_2698644) and the state of Baden-Württemberg. 
\begin{center}
\includegraphics[width=0.2\textwidth]{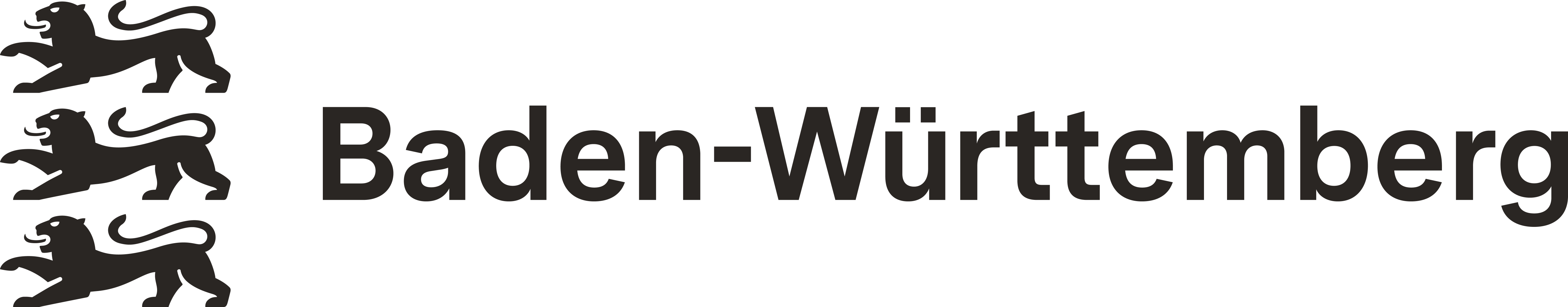} ~~~ \includegraphics[width=0.2\textwidth]{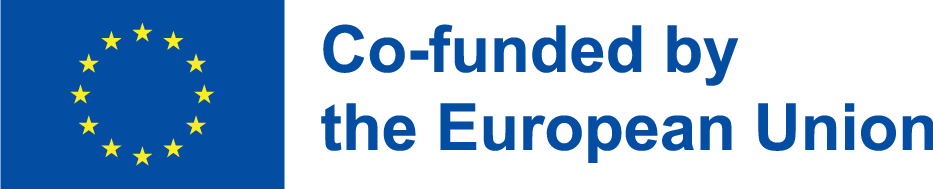} 
\end{center}
{
    \bibliographystyle{cvpr2027/ieeenat_fullname}
    \bibliography{main}
}
\clearpage
\setcounter{page}{1}
\onecolumn
{\centering\Large\textbf{\thetitle}\\\vspace{0.5em}Supplementary Material\\\vspace{1.0em}\par}
\appendix
\crefalias{section}{appendix}
\crefalias{subsection}{appendix}
\crefalias{subsubsection}{appendix}

\renewcommand{\thefigure}{A\arabic{figure}}
\renewcommand{\thetable}{A\arabic{table}}
\renewcommand{\theequation}{A\arabic{equation}}
\renewcommand{\theHfigure}{A\arabic{figure}}
\renewcommand{\theHtable}{A\arabic{table}}
\renewcommand{\theHequation}{A\arabic{equation}}
\renewcommand{\theHsection}{A\arabic{section}}
\renewcommand{\theHsubsection}{A\arabic{section}.\arabic{subsection}}
\setcounter{figure}{0}
\setcounter{table}{0}
\setcounter{equation}{0}

\noindent This supplementary gives the notation (\cref{suppsec:notation}), the pipeline that
measures the incoherence analysed in \cref{sec:analysis} (\cref{suppsec:diagnostics}), the datasets
and the measurement (\cref{suppsec:protocols}), the visibility labels and their quality
(\cref{suppsec:labels}), the probe (\cref{suppsec:probe}), visibility from external cameras
(\cref{suppsec:pose_raycast}), the Lift4D baselines (\cref{suppsec:lift4d}), the details of partial
forcing (\cref{suppsec:forcing}), the full tables and the results per category
(\cref{suppsec:categories}), the object and its observed part over the video
(\cref{suppsec:accumulation}), the flow-time convention (\cref{suppsec:flowtime}), and additional
results, visualisations and failure cases (\cref{suppsec:additional}). A website with videos
accompanies this document.

\section{Notation}
\label{suppsec:notation}

\Cref{tab:notation} lists the symbols used across the paper. The frame index is $\fidx$ and the
flow time is $\ft$, with $\ft=0$ pure noise and $\ft=1$ the clean latent, and they are never
interchanged. \Cref{tab:settings} gathers the settings of the method, which are the same in every
experiment.

\begin{table*}[ht]
\centering\small
\caption{\textbf{Notation.}}
\label{tab:notation}
\renewcommand{\arraystretch}{1.05}
\begin{tabular}{@{}l >{\raggedright\arraybackslash}p{0.78\linewidth}@{}}
\toprule
\multicolumn{2}{@{}l}{\textit{Frames and latents}}\\
\midrule
$\fidx$ & Frame index.\\
$\img{\fidx}$, $\msk{\fidx}$, $\ptmap{\fidx}$ & Image, object mask and MoGe pointmap of frame $\fidx$.\\
$\latat{\ft}$ & The latent at flow time $\ft$ within a frame.\\
$\lat{}{\fidx}$ & The clean latent of frame $\fidx$.\\
$\velfield$ & The generator's velocity field.\\
\midrule
\multicolumn{2}{@{}l}{\textit{Grids and tokens}}\\
\midrule
$\grid=\{0..63\}^3$ & \samthreed's canonical occupancy grid; its elements are \emph{cells}.\\
$\cell$ & One cell.\\
$\tokset=\{0..15\}^3$ & The $4096$ stage-1 shape tokens.\\
$\tok$ & One stage-1 token; it covers the $4^3$ cells $\cellsof{\tok}$.\\
$\tokof{\cell}$ & The stage-1 token containing cell $\cell$.\\
$\queries=\{0..31\}^3$ & The stage-2 queries, one per occupied $2^3$ block of cells.\\
$\occ{\fidx}$ & The occupied cells of frame $\fidx$.\\
\midrule
\multicolumn{2}{@{}l}{\textit{Visibility}}\\
\midrule
$\vis{\fidx}{\cell}$ & Visibility of cell $\cell$ in frame $\fidx$: \seen, \hidden{} or \unknown.\\
$\share{\fidx}{\tok}$ & Seen share: the fraction of $\tok$'s labelled cells that are \seen. The probe's training target.\\
$\probehead$ & The visibility probe.\\
$\groups$ & The blocks and flow times at which the probe reads.\\
$\probethr$ & Threshold at which the probe's probability marks a query as \seen.\\
\midrule
\multicolumn{2}{@{}l}{\textit{Evidence accumulated over the video}}\\
\midrule
$\alphac{\fidx}{\cell}$, $\betac{\fidx}{\cell}$ & Counts of occupied and free observations of cell $\cell$ after frame $\fidx$, each capped at $c_{\max}$.\\
$\occprob{\fidx}{\cell}$ & Posterior occupancy of the cell.\\
$\certain{\fidx}$ & The \emph{certain} cells after frame $\fidx$ (\cref{eq:certain}).\\
$\kappa_{\fidx}(\cell)$ & Texture certainty of a cell.\\
\midrule
\multicolumn{2}{@{}l}{\textit{Partial forcing}}\\
\midrule
$\sdeditw$, $\sdeditt$ & Blend weight and start time of the warm start (\cref{eq:sdedit}).\\
$\heldlat{\tok}$ & The clean latent a held token is held at.\\
\midrule
\multicolumn{2}{@{}l}{\textit{Metrics}}\\
\midrule
$\ciou$ & Voxel IoU of consecutive frames in the canonical grid.\\
$\fat{1}$ & F-score at a tolerance of one cell against the reference geometry.\\
\bottomrule
\end{tabular}
\end{table*}

\begin{table}[ht]
\centering\small
\caption{\textbf{Settings of \ours}, identical on both datasets.}
\label{tab:settings}
\renewcommand{\arraystretch}{1.05}
\begin{tabular}{@{}l l@{}}
\toprule
Setting & Value \\
\midrule
Sampling steps per stage & $25$ \\
Burn-in & $B=5$ frames \\
Warm start, weight and start time & $\sdeditw=\sdeditt=0.2$ \\
Probe & transformer head, threshold $\probethr=0.3$ \\
Cap of the two counts & $c_{\max}=8$ \\
Certain cells needed to hold a token & $1$ \\
Held tokens replaced until & $\ft=1$ \\
Highest conflict of a certain cell, decay of its counters & $0.5$, $0.8$ per frame \\
Release of a held token & after $3$ frames of large residual, for $3$ frames \\
Degenerate frame & occupancy IoU below $0.5$ with the last accepted frame \\
Observations for the observed part and for full texture certainty & $2$ \\
\bottomrule
\end{tabular}
\end{table}

\section{Measuring the incoherence}
\label{suppsec:diagnostics}
The four kinds of inconsistency of \cref{sec:analysis} are measured on real video, without manual
annotation, by the pipeline described here. It has two parts: a reference placement of every
frame's shape, obtained from the frame's own pointmap, and a detector that reads flips and jumps
from the sequence of orientations. It produces the numbers of \cref{tab:incoherence} and
\cref{tab:intervention}.

\subsection{A reference pose from the pointmap}
\label{suppsec:refpose}
\begin{figure*}[t]
\centering
\includegraphics[width=\linewidth]{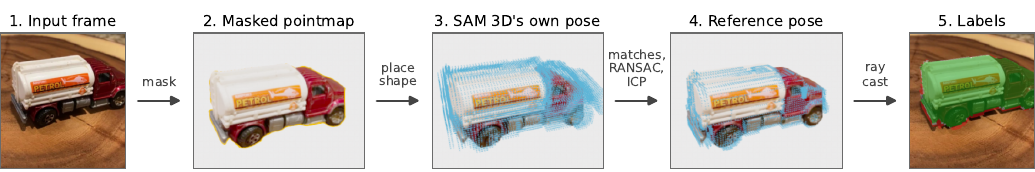}
\caption{\textbf{The reference pose and the visibility labels}, on one \cothreed frame. The cells
of the generated shape (blue) are placed on the masked pointmap, first at \samthreed's own pose,
then at the reference pose found by feature matches, RANSAC and ICP. The visibility labels of
\cref{suppsec:labels} are ray cast at the reference pose (green: seen, red: hidden).}
\label{fig:supp_refpose_pipeline}
\end{figure*}

The reference places the generated shape of a frame on that frame's MoGe pointmap, which is
already an input of \samthreed, independently of the pose \samthreed predicts
(\cref{fig:supp_refpose_pipeline}). The textured mesh is rendered from $8$ azimuths at $3$
elevations. DINOv2 ViT-L/14 patch features~\cite{oquab2023dinov2} of the masked photograph are
matched against the features of each render, mutual matches are kept, and a similarity transform
is fitted to the resulting 3D correspondences by RANSAC (confidence $0.99$, up to $10^5$ draws).
ICP~\cite{besl1992method} then refines that transform against the masked pointmap, thinned to one
point per half cell, for at most $500$ iterations. Of the two candidates, before and after ICP,
we keep the one that agrees better with the pointmap. We measure this agreement by a soft visible
surface discrepancy $\vsd\in[0,1]$: among the pixels covered by the mask or by the placed shape,
the share at which the first surface of the shape along the pixel's ray lies on the pointmap, each
pixel counted by the probability that two points at that distance belong to the same surface.

The feature matches are needed on \cothreed, where many videos show only a part of the object and
ICP started from \samthreed's pose does not converge: with them, the median $\vsd$ over $3546$
frames rises from $0.51$ to $0.58$ and the frames below $0.2$ fall from $385$ to $104$. On \dtc,
where the whole object is in view, ICP alone works as well as the two steps together.

\begin{figure*}[t]
\centering
\includegraphics[width=0.85\linewidth]{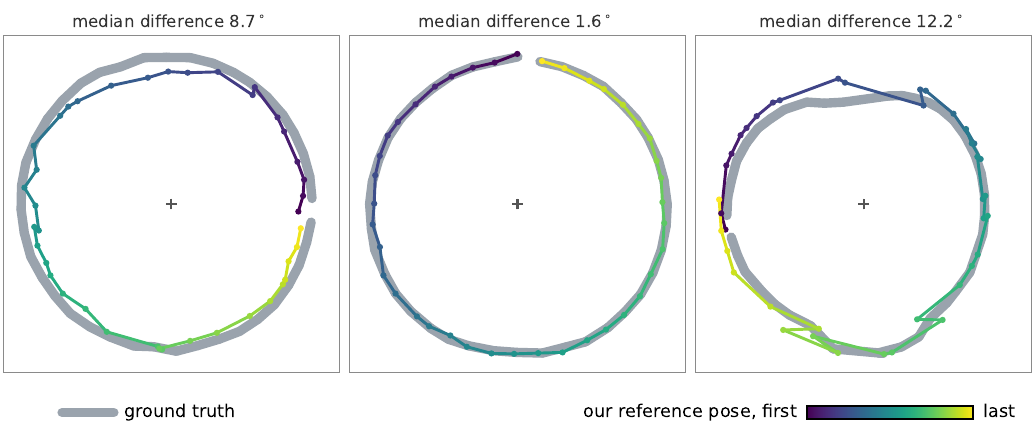}
\caption{\textbf{Our reference pose against the ground truth}, three \dtc videos. Each plot shows
the side from which the camera views the generated shape in every frame, under the ground-truth
placement and under our reference pose. The two paths coincide, with the median angle between
them over all frames given above each plot.}
\label{fig:supp_refpose_gt}
\end{figure*}

The reference is not a full camera pose. It is a placement of each frame's shape that is right
about which way the shape faces, which is what the detector below needs. On the \dtc objects with
a ground-truth placement it is within a median of $5.5^\circ$ of the ground truth, against
$8.4^\circ$ for \samthreed's own pose. \Cref{fig:supp_refpose_gt} compares the two over three
videos, once the canonical flips found by the detector are undone in both: the path of the camera
around the shape is the same smooth arc under our reference pose as under the ground truth.

\subsection{Detecting flips}

A flip is a frame, or a run of frames, whose orientation breaks the local continuity of the video
and departs from its dominant state. The detector borrows its vocabulary from optical flow: the
tracked quantity is the predicted rotation, its frame-to-frame step is a velocity, and a flip is a
motion discontinuity.

\paragraph{Residuals and allowance}
For each frame and each stride in $\{1,2,4,8\}$, the rotation is predicted by applying the
rotational velocity measured over that stride to the previous frame; the residual is the angle
between the prediction and the actual rotation. The \emph{allowance} is a robust threshold from
the video's own residuals, their median plus $k$ times their median absolute deviation, with
$k=\sqrt{2\ln n}/\Phi^{-1}(0.75)$ for $n$ residuals, the universal
threshold~\cite{donoho1994ideal}, so that the jumps it looks for cannot raise it.

\begin{figure*}[t]
\centering
\includegraphics[width=\linewidth]{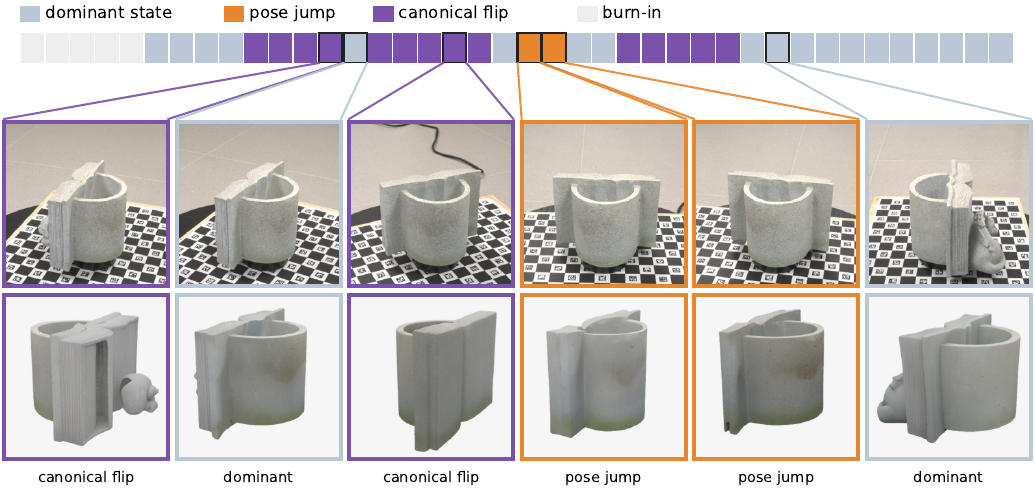}
\caption{\textbf{Orientation states of one video} (\dtc, \perframe). Top: every frame coloured by
the detector's decision. Below: the input and \samthreed's reconstruction, drawn from one fixed
canonical viewpoint, for two frames of each kind. In a pose jump the reconstruction keeps the
placement of the dominant state and only the predicted pose turns; in a canonical flip the
reconstruction itself is turned in the canonical grid.}
\label{fig:supp_states}
\end{figure*}

\paragraph{Chains and states}
Frames are scanned in order into \emph{chains}, runs of continuous orientation: a frame whose
residual exceeds the allowance at every stride, and against its direct predecessor, starts a new
chain. Chains whose orientations agree are merged into \emph{states}, and the state covering most
frames is the \emph{dominant state}. With the true cameras, a state whose world orientation
differs from the dominant one by no more than the dominant state's own spread is merged into it.
Every frame outside the dominant state counts as flipped. \Cref{fig:supp_states} shows the states
of one video.

\paragraph{Pose jump or canonical flip}
\samthreed decodes the pose and the occupancy with separate heads, so the shape's placement inside
the canonical grid can turn independently of the pose. For every flipped chain we compare its
canonical placement with that of the dominant state. If the placement is unchanged, the pose alone
turned, and the frames are \emph{pose jumps}. If the placement turned with the pose, they are
\emph{canonical flips}. A shape can also turn while the pose holds; such frames sit inside the
dominant state, so each of its frames is tested under every turn the video showed, and counts as a
canonical flip when a turn brings it closer to the dominant placement. Symmetric shapes, for which
the test cannot decide, inherit the decision of the nearest decided chain. None of these tests
needs a camera.

\subsection{The latent intervention on both datasets}
\label{suppsec:intervention}

\Cref{supptab:intervention} extends \cref{tab:intervention} to every metric and to \cothreed. On
both datasets, carrying the pose leaves every shape and texture column unchanged, and carrying the
shape removes nearly all canonical flips and lowers the rotation change ($45.6^\circ$ to
$32.1^\circ$ on \cothreed). The pose jumps are the exception: on \cothreed, carrying the shape alone
raises them slightly ($10.8\%$ to $12.0\%$), and carrying the pose alone reduces them the most
($8.9\%$).

\begin{table*}[t]
\centering\small
\caption{\textbf{Warm start analysis, all metrics on both datasets.} The full version of \cref{tab:intervention}: `None' is no warm start, \ie \perframe. Each frame is initialised from the previous one by carrying the named latent groups and nothing else. Carrying the pose leaves every shape and texture column \emph{identical} to \perframe: shape tokens never attend to pose tokens. Carrying the shape removes the canonical flips and, without touching the pose tokens, lowers the rotation change on both datasets.}
\label{supptab:intervention}
\renewcommand{\arraystretch}{1.12}
\setlength{\tabcolsep}{4pt}
\begin{tabular}{@{}l ccc cc cc cc cc@{}}
\toprule
 & \multicolumn{3}{c}{shape} & \multicolumn{2}{c}{flips\,/\,jumps (\% frames)} & \multicolumn{2}{c}{pose} & \multicolumn{2}{c}{texture consist.} & \multicolumn{2}{c}{texture accuracy} \\
\cmidrule(lr){2-4}\cmidrule(lr){5-6}\cmidrule(lr){7-8}\cmidrule(lr){9-10}\cmidrule(lr){11-12}
Warm start & $\ciou\uparrow$ & $\fat{1}$$\uparrow$ & CD$\downarrow$ & can.\,$\downarrow$ & pose\,$\downarrow$ & rot.\,$\downarrow$ & scale\,$\downarrow$ & PSNR$\uparrow$ & LPIPS$\downarrow$ & PSNR$\uparrow$ & LPIPS$\downarrow$ \\
\midrule
\multicolumn{12}{@{}l}{\textit{\dtc (105 videos, 22 categories)}}\\
None & $0.591$ & $55.7$ & $1.59$ & $5.5$ & $16.0$ & $24.8$ & $4.4$ & $21.3$ & $0.096$ & $14.4$ & $0.203$ \\
Pose tokens & $0.591$ & $55.7$ & $1.59$ & $4.1$ & $12.0$ & $16.5$ & $4.4$ & $21.3$ & $0.096$ & $14.4$ & $0.203$ \\
Shape tokens & $\mathbf{0.911}$ & $63.8$ & $\mathbf{1.22}$ & $\mathbf{0.0}$ & $8.7$ & $13.5$ & $3.8$ & $\mathbf{23.8}$ & $\mathbf{0.060}$ & $14.7$ & $0.191$ \\
Full latent & $0.906$ & $\mathbf{64.0}$ & $\mathbf{1.22}$ & $\mathbf{0.0}$ & $\mathbf{7.7}$ & $\mathbf{11.1}$ & $\mathbf{3.7}$ & $\mathbf{23.8}$ & $\mathbf{0.060}$ & $\mathbf{14.8}$ & $\mathbf{0.189}$ \\
\midrule
\multicolumn{12}{@{}l}{\textit{\cothreed (500 videos, 50 categories)}}\\
None & $0.491$ & $44.3$ & $2.83$ & $1.5$ & $10.8$ & $45.6$ & $13.3$ & $18.8$ & $0.146$ & $13.5$ & $0.247$ \\
Pose tokens & $0.491$ & $44.3$ & $2.83$ & $0.7$ & $\mathbf{8.9}$ & $34.6$ & $13.0$ & $18.8$ & $0.146$ & $13.5$ & $0.247$ \\
Shape tokens & $\mathbf{0.927}$ & $49.9$ & $2.20$ & $0.1$ & $12.0$ & $32.1$ & $12.0$ & $\mathbf{21.9}$ & $\mathbf{0.090}$ & $\mathbf{13.7}$ & $\mathbf{0.241}$ \\
Full latent & $0.922$ & $\mathbf{50.0}$ & $\mathbf{2.19}$ & $\mathbf{0.0}$ & $9.9$ & $\mathbf{29.1}$ & $\mathbf{11.8}$ & $21.8$ & $0.091$ & $\mathbf{13.7}$ & $\mathbf{0.241}$ \\
\bottomrule
\end{tabular}
\end{table*}

\section{Datasets and protocols}
\label{suppsec:protocols}

\Cref{tab:datasets} gives some additional details about the two protocols. The reconstruction experiments use the upper block; the probe is selected, trained and validated on the lower one.

\begin{table}[t]
\centering\small
\caption{\textbf{Protocols.} \cothreed is the in-the-wild setting the method targets; \dtc is the
control that supplies exact geometry, camera and therefore exact per-voxel visibility. The probe is
developed on the subset in the lower block; kept frames are those passing the label quality gate
of \cref{suppsec:labels}.}
\label{tab:datasets}
\renewcommand{\arraystretch}{1.12}
\setlength{\tabcolsep}{4pt}
\begin{tabular}{@{}l c c@{}}
\toprule
 & \cothreed & \dtc \\
\midrule
role & in the wild & control \\
reference & stereo cloud & scanned mesh \\
camera at test time & none & none \\
videos & $500$ & $105$ \\
categories & $50$ & $22$ \\
\midrule
\multicolumn{3}{@{}l}{\textit{probe development}}\\
videos & $30$ ($10$ categories) & $105$ ($59$ objects) \\
kept frames & $1466$ & $4117$ \\
folds split by & category & object \\
\bottomrule
\end{tabular}
\end{table}

\paragraph{Measurement}
Accuracy compares a reconstruction with the reference geometry of the dataset, the scanned surface
on \dtc and the stereo cloud on \cothreed. The two do not live in the same frame: the reference
geometry is in the dataset's world, and a reconstruction is in the generator's canonical grid. A
\emph{placement}, a rotation, translation and scale from the canonical grid to the world, is
therefore needed before any distance can be measured. We estimate one placement per video and per
method, by registering the reconstructions to the reference geometry on a subset of the frames and keeping the placement with the best median score over the video.

\section{Visibility labels}
\label{suppsec:labels}

\paragraph{Procedure}
Given a frame's occupied cells $\occ{\fidx}$, mask $\msk{\fidx}$ and pointmap $\ptmap{\fidx}$:
\begin{enumerate}[leftmargin=*,itemsep=1pt,topsep=2pt]
  \item Convert the pointmap to dataset units by the median ratio of its depth to the reference
    depth. On \dtc the scanned depth is used directly.
  \item Place the shape by the procedure of \cref{suppsec:refpose}
    (\cref{fig:supp_refpose_pipeline}).
  \item Ray cast from the pointmap camera through every pixel of the mask: the first occupied cell
    along a ray is \seen{} and the cells behind it are \hidden. Cells reached only through the
    border of the mask, where neither the surface nor the background can be trusted, are
    \unknown. Empty cells that a ray crosses clearly in front of its hit are observed \emph{free},
    which supplies $\betac{\fidx}{\cdot}$ in \cref{sec:method_evidence}. How far in front is set
    per video from the pointmaps themselves, as the distance at which two points of different
    frames are as likely as not to lie on the same surface; on \dtc, whose geometry is exact, it is
    a fixed value.
  \item Per token, $\share{\fidx}{\tok}$ is the \seen{} fraction of its labelled cells; tokens
    with only \unknown{} cells get no target. A token is \emph{pure seen} when every labelled cell
    is \seen, \emph{pure hidden} when none is, and \emph{mixed} otherwise. The natural mix on
    \cothreed stage~1 is about $5\%$ pure seen, $26\%$ mixed and $69\%$ pure hidden, which is why
    \cref{tab:probe_full} reports the average precision beside the AUC.
  \item Frames whose placement agrees poorly with the pointmap are discarded. The agreement is
    the $\vsd$ of \cref{suppsec:refpose}, and a frame is discarded when its $\vsd$ lies below the
    median of its video by more than $k$ times the median absolute deviation, with
    $k=\sqrt{2\ln n}/0.674$ for a video of $n$ frames ($k\approx4$ for $n=40$), the largest
    deviation expected from noise alone. This discards $4\%$ of the \cothreed frames and $2\%$ of
    the \dtc frames.
\end{enumerate}

\paragraph{How good are the labels?}
This matters, because the probe of \cref{sec:method_probe} can be no better than its pseudo-labels
unless it generalises past them, and \cref{tab:probe} shows that it does. Against true visibility
from scanned \dtc geometry, the token labels have precision $0.956$ to $0.996$ but recall
only $0.60$ to $0.74$, giving F1 $0.75$ to $0.84$. At the cell level recall is $0.23$ to $0.55$,
because the truth counts the inner layer of \samthreed's shell as seen while a first-hit cast
never can. The pseudo-labels are therefore \emph{precise and conservative}: what they mark seen is almost
always seen, and they miss a third of the truly seen tokens. We report both levels: the token is
the unit the hold acts on, and the cell is the harsher measure.

\paragraph{The size of the object on \dtc}
On \dtc, MoGe underestimates the focal length, with a median of $3071$\,px against the true
$4017$\,px, which makes the object about $1.3$ times too large for its distance. The fit of the
labels absorbs this in its scale, but the ray cast from \samthreed's own pose does not, and is
weaker for it. \Cref{tab:pose_raycast} measures the consequence: correcting the centre and the
size of the object raises that ray cast from an \auc{} of $0.74$ to $0.89$ on \dtc.

\section{The probe}
\label{suppsec:probe}

\subsection{What can be read}

\samthreed's shape tokens cross-attend to the conditioning in every block of both stages. At a
given block $\blk$ of stage $\stage$ and flow time $\ft$, which we call a \emph{place}
$\place=(\stage,\blk,\ft)$, three different quantities can be read from that cross-attention, and
they answer three different questions:
\begin{itemize}[leftmargin=*,itemsep=1pt,topsep=2pt]
  \item \rstate, the query $\query{\stage}{\blk}{\cell,\ft}$ entering the attention: what the
    token currently represents, before it reads anything.
  \item \rread, the attention-weighted sum of conditioning values: what the token pulls in from
    the image, mask and pointmap at this block.
  \item \rlook, statistics of the attention geometry rather than its content: for every head and
    conditioning stream, the attention mass falling inside the object mask, the mass on the
    border of the mask, the entropy and peak of the distribution, its top-8 mass, its spatial entropy,
    and the mean pointmap depth of the patches attended to.
\end{itemize}
A \emph{group} $\group=(\place,\readout)$ is a place with a readout, and a probe reads a set of
groups $\groups$.

\rlook deserves a note, because it is the readout that corresponds to existing practice.
MV-SAM3D~\cite{li2026mvSAM3d} weights each view's denoising update per voxel by two signals: the
entropy of the view's cross-attention and, in its second stage, a visibility ray cast from an
external depth model. Both estimate how much a voxel's generation rests on a given view. \rlook{}
measures this inside the model, and contains the attention entropy among its statistics. Our
result is that \rlook{} does carry visibility, and more of it than \rread{}, but consistently less
than \rstate{} (\cref{tab:places}): the token's own representation is a better visibility signal
than the geometry of its attention.

\subsection{Features}
Each $1024$-dimensional query is projected to $512$ dimensions by a fixed random matrix
$\proj{\stage}$, drawn once per stage. This halves the memory needed to keep the queries of every
candidate place while selecting where to read, at a cost of at most $0.02$ \auc; $128$ dimensions
would cost up to $0.08$. The matrix is drawn from \samthreed's sampling seed, so a saved head is
used with the seed it was trained under.

\subsection{Selecting where to read}
We score one linear probe per readout, block and flow time on its own (\cref{tab:places}), and
read where the score is highest. In stage~1 this is the \rstate{} of block~5, with block~6 next,
in the middle of the sampling trajectory. We hypothesise that the first steps of stage~1 settle
the geometry from the pointmap, and that the model then refines it according to which parts are
visible, so that visibility becomes readable once the geometry is mostly fixed. In stage~2 the
\rstate{} already carries visibility at the first sampling step: this stage adds texture and fine
detail to a fixed geometry, for which it needs to know from the start which part of the object the
image shows. The probe reads blocks $5$ and $6$ at two flow times in stage~1, and blocks $5$, $7$
and $11$ at the first two steps in stage~2. The same map computed on \dtc puts stage~1 at block~5
and stage~2 at block~7 in all three folds.

\begin{table}[t]
\centering\small
\caption{\textbf{Where visibility lives, and in which readout.} Best single place per readout, one
linear probe per group over all 24 blocks and 12 flow times ($864$ per stage), balanced token
samples. The \auc{} is the mean $\pm$ standard deviation over three \cothreed folds of the best
place's score; the location spans the best places of the folds. \rstate{} wins in both stages and every fold; \rlook{}, the
readout that corresponds to the external visibility weights of MV-SAM3D~\cite{li2026mvSAM3d},
comes second. The winning place is shallow, and in stage~2 it is the first sampling step.}
\label{tab:places}
\renewcommand{\arraystretch}{1.12}
\setlength{\tabcolsep}{5pt}
\begin{tabular}{@{}l l c c@{}}
\toprule
Stage & Readout & Best location & $\auc$ \\
\midrule
\multirow{3}{*}{1}
 & \rstate & block $5$, $\ft=0.30$--$0.37$ & $\mathbf{0.951{\scriptstyle\pm0.005}}$ \\
 & \rlook  & block $5$, $\ft=0.30$--$0.46$ & $0.926{\scriptstyle\pm0.005}$ \\
 & \rread  & blocks $4$--$6$, $\ft=0.18$--$0.30$ & $0.906{\scriptstyle\pm0.006}$ \\
\midrule
\multirow{3}{*}{2}
 & \rstate & block $7$, $\ft=0.04$--$0.12$ & $\mathbf{0.944{\scriptstyle\pm0.008}}$ \\
 & \rlook  & block $5$, $\ft=0.04$--$0.12$ & $0.907{\scriptstyle\pm0.008}$ \\
 & \rread  & blocks $5$--$9$, $\ft=0.04$--$0.48$ & $0.888{\scriptstyle\pm0.008}$ \\
\bottomrule
\end{tabular}
\end{table}

\subsection{Architecture and training}
The selected places give $4\times512=2048$ input dimensions in stage~1 and $6\times512=3072$ in
stage~2. Each dimension is standardised on the training frames, clipped at ten spreads, and a
Fourier encoding of the token's grid position is appended ($6$ frequencies, sine and cosine, three
axes: $36$ parameters). We use two heads:
\begin{itemize}[leftmargin=*,itemsep=1pt,topsep=2pt]
  \item \emph{linear}: one matrix, $2085$ parameters in stage~1 and $3109$ in stage~2;
  \item \emph{transformer}: a linear input map to width $256$, four pre-norm encoder
    layers (width $256$, $8$ heads, feed-forward $1024$, GELU, dropout $0.1$) over all tokens of
    the frame with key padding, then a linear output; $3{,}693{,}569$ parameters in stage~1 and
    $3{,}955{,}713$ in stage~2.
\end{itemize}
Training minimizes binary cross-entropy against the soft target $\share{\fidx}{\tok}$ over
labelled tokens: AdamW~\cite{kingma2015adam}, learning rate $3\times10^{-4}$, weight decay
$10^{-2}$, $8$ frames per batch, $30$ epochs, keeping the epoch with the lowest validation loss.
Validation is the sequences of the next fold in half the categories. A single temperature $\temp$
is then fitted on the validation tokens by minimizing the same loss in $z/\temp$.

\subsection{Full metrics and controls}

\Cref{tab:probe_stages} gives the accuracy and generalization of the probe at both resolutions; the
main text reports its stage-1 half.

\begin{table*}[t]
\centering\small
\caption{\textbf{Visibility from \samthreed's latent tokens: accuracy and generalisation.} \auc{} separating seen from hidden tokens on held-out frames. \emph{Pseudo} scores against the labels of our pseudo-label pipeline (\cref{suppsec:labels}); \emph{GT} scores against the exact visibility of the scanned \dtc objects. The pseudo-label pipeline is the reference of the pseudo columns (ref.) and is itself scored against the truth. Every probe is evaluated on both datasets.}
\label{tab:probe_stages}
\renewcommand{\arraystretch}{1.12}
\setlength{\tabcolsep}{5pt}
\begin{tabular}{@{}l l c cc c cc@{}}
\toprule
 & & \multicolumn{3}{c}{stage 2 (per $32^3$ cell)} & \multicolumn{3}{c}{stage 1 (per $16^3$ token)} \\
\cmidrule(lr){3-5}\cmidrule(l){6-8}
 & & \cothreed & \multicolumn{2}{c}{\dtc} & \cothreed & \multicolumn{2}{c}{\dtc} \\
\cmidrule(lr){3-3}\cmidrule(lr){4-5}\cmidrule(lr){6-6}\cmidrule(l){7-8}
Method & Trained on & pseudo & pseudo & GT & pseudo & pseudo & GT \\
\midrule
own-pose + ray cast & -- & $0.773$ & $0.709$ & $0.638$ & $0.784$ & $0.722$ & $0.714$ \\
pseudo-annotation & -- & ref. & ref. & $0.774$ & ref. & ref. & $0.883$ \\
\midrule
probe, linear & \cothreed & $0.976$ & $0.971$ & $\mathbf{0.872}$ & $0.971$ & $0.965$ & $0.895$ \\
probe, transformer & \cothreed & $\mathbf{0.980}$ & $0.978$ & $0.773$ & $0.973$ & $\mathbf{0.973}$ & $0.902$ \\
probe, linear & \dtc & $0.974$ & $0.976$ & $0.870$ & $0.964$ & $0.971$ & $0.907$ \\
probe, transformer & \dtc & $0.975$ & $\mathbf{0.980}$ & $0.835$ & $0.965$ & $\mathbf{0.973}$ & $\mathbf{0.923}$ \\
\bottomrule
\end{tabular}
\end{table*}

\paragraph{Threshold}
A query's cells are marked \seen{} when the probe's probability reaches $\probethr=0.3$. The value
is below one half because the labels the probe was trained on are conservative
(\cref{suppsec:labels}): they miss about a third of the truly seen tokens, and a lower threshold
recovers part of them: against the ground truth of the four \dtc
objects, lowering the threshold from $0.5$ to $0.3$ raises the recall from $0.36$ to $0.50$ while
the precision goes from $0.92$ to $0.90$.
\begin{figure*}[t]
\centering
\includegraphics[width=0.92\linewidth]{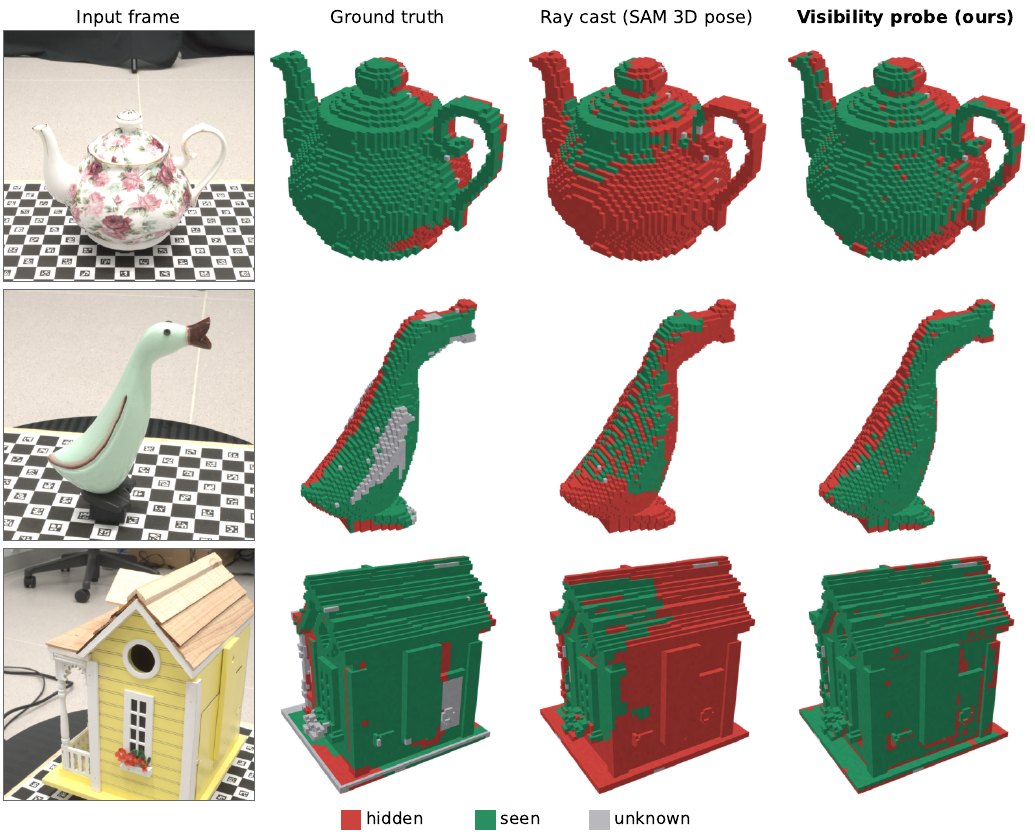}
\caption{\textbf{Visibility from the probe against a ray cast}, on three \dtc objects with
ground-truth visibility. The generated shape is placed as the input frame shows the object and
viewed from the camera turned by $35^\circ$ about the vertical axis. The ray cast from
\samthreed's own pose marks most of the observed surface as hidden, because the pose it is cast
from is off. The probe, drawn at its threshold $\probethr$ and held out from these objects, is
close to the ground truth. A unit of $2^3$ cells is drawn as seen when most of its cells are; grey
units have no ground-truth label. The frames are those where the ray cast fails most.}
\label{fig:supp_probe_grid}
\end{figure*}
\Cref{fig:supp_probe_grid} compares the thresholded probe with the ray cast from \samthreed's own
pose and with the ground truth on three objects.

\paragraph{Both stages and the capacity of the head}
The probe reads blocks 5 and 6 of stage~1 at flow times $\ft\approx0.30$ and $0.37$, and blocks 5,
7 and 11 of stage~2 at its first two sampling steps. Against the pseudo-labels the transformer is
ahead of the linear probe by $0.001$ to $0.004$ (\cref{tab:probe_full}). Against the ground truth the order depends on the
stage: in stage~2 the linear probe is ahead by $0.04$ to $0.05$ whichever dataset it was trained
on, and in stage~1 the transformer trained on \cothreed falls below the pseudo-label pipeline
($0.866$), which suggests that the extra capacity partly fits the errors of its labels. In stage~2
all probes are above the pseudo-label pipeline on all four objects. The method reads the stage-2
transformer, chosen on the pseudo-label metrics for its calibration.

\paragraph{Metrics and splits}
The \auc{} is computed over the tokens that are purely seen or purely hidden, with a bootstrap over
the test videos, and we also report the average precision. The cross-validation uses 30
\cothreed videos, three from each of ten categories, and the 105 \dtc videos; since 46 of the 59
\dtc objects appear under two lightings, \dtc is split by object.

\Cref{tab:probe_full} gives the cross-validation of the probe against the pseudo-labels, per
dataset and stage, beside three controls: the token's grid position alone, the ray cast from \samthreed's own
pose, and an MLP on position and that pose.

\begin{table*}[t]
\centering\small
\caption{\textbf{The probe and its controls under cross-validation.} \auc{} and average precision (AP) against the pseudo-labels of \cref{suppsec:labels}, mean $\pm$ standard deviation over three folds of held-out videos, each probe trained and tested on the same dataset. The controls read the token's grid position, a ray cast from \samthreed's own pose, or an MLP on position and that pose. \cref{tab:probe_stages} scores the probes across datasets and against the ground truth.}
\label{tab:probe_full}
\renewcommand{\arraystretch}{1.12}
\setlength{\tabcolsep}{4pt}
\resizebox{\linewidth}{!}{%
\begin{tabular}{@{}l cc cc cc cc@{}}
\toprule
 & \multicolumn{4}{c}{stage 2 (per $32^3$ cell)} & \multicolumn{4}{c}{stage 1 (per $16^3$ token)} \\
\cmidrule(lr){2-5}\cmidrule(l){6-9}
 & \multicolumn{2}{c}{\cothreed} & \multicolumn{2}{c}{\dtc} & \multicolumn{2}{c}{\cothreed} & \multicolumn{2}{c}{\dtc} \\
\cmidrule(lr){2-3}\cmidrule(lr){4-5}\cmidrule(lr){6-7}\cmidrule(l){8-9}
Method & \auc & AP & \auc & AP & \auc & AP & \auc & AP \\
\midrule
position only & $0.596{\scriptstyle\pm0.010}$ & -- & $0.651{\scriptstyle\pm0.007}$ & -- & $0.630{\scriptstyle\pm0.012}$ & -- & $0.679{\scriptstyle\pm0.018}$ & -- \\
own-pose + ray cast & $0.773{\scriptstyle\pm0.021}$ & -- & $0.709{\scriptstyle\pm0.009}$ & -- & $0.784{\scriptstyle\pm0.023}$ & -- & $0.722{\scriptstyle\pm0.005}$ & -- \\
position + own pose & $0.726{\scriptstyle\pm0.020}$ & -- & $0.764{\scriptstyle\pm0.009}$ & -- & $0.706{\scriptstyle\pm0.075}$ & -- & $0.813{\scriptstyle\pm0.013}$ & -- \\
\midrule
probe, linear & $0.976{\scriptstyle\pm0.004}$ & $0.868{\scriptstyle\pm0.019}$ & $0.976{\scriptstyle\pm0.006}$ & $0.864{\scriptstyle\pm0.020}$ & $0.971{\scriptstyle\pm0.006}$ & $0.815{\scriptstyle\pm0.034}$ & $0.971{\scriptstyle\pm0.002}$ & $0.803{\scriptstyle\pm0.009}$ \\
probe, transformer & $\mathbf{0.980{\scriptstyle\pm0.005}}$ & $\mathbf{0.890{\scriptstyle\pm0.020}}$ & $\mathbf{0.980{\scriptstyle\pm0.006}}$ & $\mathbf{0.888{\scriptstyle\pm0.024}}$ & $\mathbf{0.972{\scriptstyle\pm0.007}}$ & $\mathbf{0.836{\scriptstyle\pm0.035}}$ & $\mathbf{0.973{\scriptstyle\pm0.003}}$ & $\mathbf{0.837{\scriptstyle\pm0.012}}$ \\
\bottomrule
\end{tabular}}
\end{table*}

\subsection{Inference}
The probe adds no forward pass. Forward pre-hooks copy the queries entering the cross-attention of
the chosen blocks during \samthreed's normal sampling, at the chosen steps and on the conditional
pass of classifier-free guidance. After sampling, the queries of the occupied tokens are
projected, standardised with the head's stored statistics and scored in one pass per stage. The
measured cost is $0.03$ to $0.08$\,s on frames of $7$ to $11$\,s, under one percent of the compute time.

\section{Would better cameras give visibility?}
\label{suppsec:pose_raycast}
The methods that weight views per voxel obtain visibility geometrically: cameras from a pose-free
reconstructor, then a ray cast. One could expect that route to work if only the cameras were good
enough. \Cref{tab:pose_raycast} tests this by changing nothing but where the pose comes from, on
exactly the tokens and labels the probe is scored on.

\paragraph{Protocol}
An external reconstructor gives the motion of the camera, not the pose of the object in the
camera, and \samthreed builds every frame in its own canonical frame. The pose of a frame is
therefore the frame's external camera composed with one alignment per video, the object's
rotation, centre and size in the reconstructor's world, which has to come from somewhere and
comes from \samthreed: a consensus of its per-frame rotations, a robust fit of its translations
against the camera centres, and the median of its scales. Each frame also keeps \samthreed's own
flip state, which no camera can supply. The cameras thus carry everything that changes over
time. We run Depth Anything~3~\cite{lin2025depthAny3}, as MV-SAM3D~\cite{li2026mvSAM3d} does,
VGGT~\cite{wang2025vggt} and DUSt3R~\cite{wang2024dust3r} on the full frames, and the dataset's
ground-truth cameras as the limit of the route.

\begin{table*}[t]
\centering\small
\caption{\textbf{Visibility from cameras and a ray cast, against the probe.} \auc{} of seen against
hidden tokens with respect to the pseudo-labels, all videos pooled; the probe is its range over
three folds. Only the source of the pose changes between rows: tokens, reference surface, masks,
intrinsics and the ray cast are the same. Camera error is the median over frames against the
ground-truth cameras, rotation in degrees and object-centre offset in cells. The three
\emph{diagnostic} rows keep the ground-truth cameras and take part of the per-video placement of
the object from the pose the pseudo-labels were cast from; they use label information and are not
baselines.}
\label{tab:pose_raycast}
\renewcommand{\arraystretch}{1.12}
\setlength{\tabcolsep}{5pt}
\begin{tabular}{@{}l cc cc cc cc@{}}
\toprule
 & \multicolumn{4}{c}{\auc{} $\uparrow$} & \multicolumn{4}{c}{camera error $\downarrow$} \\
\cmidrule(lr){2-5}\cmidrule(lr){6-9}
 & \multicolumn{2}{c}{\dtc} & \multicolumn{2}{c}{\cothreed} & \multicolumn{2}{c}{\dtc} & \multicolumn{2}{c}{\cothreed} \\
\cmidrule(lr){2-3}\cmidrule(lr){4-5}\cmidrule(lr){6-7}\cmidrule(lr){8-9}
Pose from, then ray cast & stage 1 & stage 2 & stage 1 & stage 2 & rot. & centre & rot. & centre \\
\midrule
\samthreed's own pose & $0.722$ & $0.709$ & $0.785$ & $0.773$ & $8.86$ & $9.27$ & $9.86$ & $8.44$ \\
DUSt3R cameras~\cite{wang2024dust3r} & $0.722$ & $0.709$ & $0.778$ & $0.772$ & $2.04$ & $11.33$ & $1.47$ & $2.67$ \\
VGGT cameras~\cite{wang2025vggt} & $0.732$ & $0.719$ & $0.782$ & $0.774$ & $0.92$ & $1.20$ & $0.54$ & $0.95$ \\
Depth Anything 3 cameras~\cite{lin2025depthAny3} & $0.734$ & $0.719$ & $0.779$ & $0.772$ & $0.26$ & $0.58$ & $1.07$ & $1.23$ \\
ground-truth cameras & $0.735$ & $0.720$ & $0.781$ & $0.774$ & $0$ & $0$ & $0$ & $0$ \\
\midrule
\multicolumn{9}{@{}l}{\textit{diagnostic: ground-truth cameras, object placement taken from the labels' pose}}\\
\quad rotation and flips & $0.774$ & $0.759$ & $0.806$ & $0.797$ & & & & \\
\quad centre and size & $0.893$ & $0.882$ & $0.881$ & $0.871$ & & & & \\
\quad rotation, flips, centre and size & $0.961$ & $0.956$ & $0.907$ & $0.899$ & & & & \\
\midrule
probe & $\mathbf{0.970}$--$\mathbf{0.976}$ & $\mathbf{0.971}$--$\mathbf{0.986}$ & $\mathbf{0.963}$--$\mathbf{0.980}$ & $\mathbf{0.974}$--$\mathbf{0.986}$ & & & & \\
\bottomrule
\end{tabular}
\end{table*}

\paragraph{Good cameras are not enough}
Depth Anything~3 and VGGT are within about one degree and one cell of the ground-truth cameras, an
order of magnitude better than \samthreed's own pose, and they buy almost nothing: the ray cast
moves from $0.72$ to $0.73$ on \dtc and does not move on \cothreed. The ground-truth cameras
themselves do no better. The camera is not what limits a ray cast.

A ray cast needs the object placed in the camera, and three parts of that placement are wrong
whatever the cameras are. The \emph{rotation} and the \emph{flips}: against the pose the
pseudo-labels are cast from, every route that takes its alignment from \samthreed is off by more
than $45^\circ$ on $16.7\%$ of the \dtc frames and $11.7\%$ of the \cothreed frames, because each
frame's flip is \samthreed's own. The \emph{centre} and the \emph{size}: the object is about
$1.28$ times too large for its distance on \dtc and $1.19$ times on \cothreed, the error mentionned in \cref{suppsec:labels}. The diagnostic rows of \cref{tab:pose_raycast} correct these parts one at a
time, with the ground-truth cameras. Correcting the rotation and the flips gains $0.04$ on \dtc;
correcting the centre and the size gains $0.16$; correcting both brings the cast to $0.96$, within
$0.01$ to $0.03$ of the probe. On \cothreed the same correction reaches $0.90$ to $0.91$.

\paragraph{Reading}
The geometric route can therefore match the probe, but only once the object's rotation, flip
state, centre and size are right, and none of these comes from a camera estimator. In the
diagnostic rows they are taken from the pose the pseudo-labels themselves were cast from, which
needs a fit of every frame to its pointmap and, in this table, makes those rows partly circular:
they approach the labels by construction, most directly on \cothreed. The probe reaches the same
level with none of it. It uses no camera, no placement of the object and no ray, only the
generator's own states during its normal sampling pass, and it is the only row of the table that
is above $0.96$ without additional input.

\section{Lift4D: prior and full pipeline}
\label{suppsec:lift4d}

Lift4D~\cite{litman2026lift4d} consists of two parts, which \cref{tab:baselines} reports as two
rows because they differ in what they require.

\paragraph{The prior (online)}
The Single-view Reconstruction Prior of Lift4D runs \samthreed causally over the video. The first
frame is generated from noise, and stage~1 of every later frame starts at flow time
$\sdeditt=0.2$ from the previous frame's clean latent noised to that time, which is the
initialisation of \cref{eq:sdedit}, while stage~2 starts from noise as usual. Nothing is held and
no account is kept of what was observed.

\paragraph{The full pipeline (offline)}
The full method adds three components that need the whole video. First, it replaces the
monocular pointmap by the depth and intrinsics of Depth Anything~3~\cite{lin2025depthAny3},
estimated jointly over all frames, so that even its per-frame generation is no longer online in
its inputs. Second, it fits one deformable set of Gaussians, initialised from the first frame and
driven by control nodes, to the per-frame reconstructions of all frames. Third, it refines the
appearance of these Gaussians against every frame of the video, and completes the parts that no
frame shows with the guidance of Stable Zero123, a novel-view diffusion model trained on
multi-view renders, which it uses as is. We run the released code unchanged, and it is the row
\emph{Lift4D} of the offline block; the two optimisation stages account for its run time of about
two and a half hours per video.

\section{Partial forcing: details}
\label{suppsec:forcing}

\paragraph{Random tokens}
The \emph{random tokens} control of \cref{tab:ablation} runs the full method and changes only which
tokens are held. Instead of the tokens whose cells the evidence record marks as certain, every one
of the $4096$ shape tokens of stage~1 is held with probability one half, drawn independently and
again at every frame. A token drawn at a frame is held at the latent it had in the last accepted
frame, exactly as an observed token would be; the probe, the record, the warm start and the burn-in
are unchanged. The control therefore keeps the act of holding and removes the information about
what was observed.

\paragraph{Burn-in}
The burn-in delays the first held frame by $B$ frames, during which the method returns plain
\samthreed frames. Its purpose differs from that of a Markov chain's burn-in: a chain waits for the
sampler to forget its start, whereas ours selects the start that the rest of the video will
remember.

\paragraph{Warm start}
Translation and scale are expressed in each frame's own pointmap units, which is why the blend of
\cref{eq:sdedit} is weak: at $\sdeditw=0.2$ the pose groups remain free to follow the current
frame.

\paragraph{Hold set and override}
The tokens held at frame $\fidx$ are those with at least $\kcells=1$ certain cell,
\begin{equation}
\holdset{\fidx}=\{\tok\in\tokset:\ |\cellsof{\tok}\cap\certain{\fidx-1}|\ge\kcells\},
\end{equation}
minus the tokens under an active release. The latent a token is held at is not refreshed while it
stays held, and a token whose cells stop being certain leaves the hold. The replacement of
\cref{eq:hold} is applied while $\ft<\holdt$, with $\holdt=1$, and is implemented as a velocity
override that leaves the sampler unchanged: for a step from $\ft$ to $\ft'$ and
$\tok\in\holdset{\fidx}$,
\begin{equation}
\velfield(\tok)\leftarrow\frac{(1-\ft')\,\noise(\tok)+\ft'\,\heldlat{\tok}-\latat{\ft}(\tok)}{\ft'-\ft}.
\end{equation}

\paragraph{Evidence record}
The counts of \cref{sec:method_evidence} are those of a Beta posterior on the occupancy of a cell,
whose mean and total evidence are
\begin{equation}
\occprob{\fidx}{\cell}=\frac{\tfrac12+\alphac{\fidx}{\cell}}{1+\alphac{\fidx}{\cell}+\betac{\fidx}{\cell}},
\qquad
\evid{\fidx}{\cell}=\alphac{\fidx}{\cell}+\betac{\fidx}{\cell}.
\end{equation}
A certain cell must in addition not be contradicted by what \samthreed generates freely. A second
pair of counters, decayed by $0.8$ per frame, records whether the generator predicts a cell
occupied or empty at the cells near the object that lie outside the held tokens; their
disagreement is a conflict score $c_{\fidx}(\cell)\in[0,1]$, zero where nothing has voted, and a
certain cell requires $c_{\fidx}(\cell)\le\tfrac12$. Because both counts are capped, a cell
observed occupied eight times can be brought back to a tie by free observations and then leaves
the object. A frame rejected as degenerate writes nothing to the record.

\paragraph{Release}
Before the override is applied at a step, the model's own estimate of a held token's clean latent
is $\cleanest{\tok}=\latat{\ft}(\tok)+(1-\ft)\,\velfield(\latat{\ft},\ft)(\tok)$. We keep the
residual $\|\cleanest{\tok}-\heldlat{\tok}\|$ of the final step and compare it with a robust bound
$\relthresh$, the median over the held tokens plus a multiple of their median absolute deviation.
A token above the bound on three consecutive frames is released, and cannot re-enter the hold for
three frames.

\paragraph{Texture}
In stage~2 the features of the certain cells are held throughout the trajectory. Any other cell
that existed in the previous accepted frame is held only while
$\ft<(1-\pvis{\fidx}{\cell})\,\kappa_{\fidx}(\cell)$, with $\pvis{\fidx}{\cell}$ the probe's probability
that the frame sees the cell, so that a cell the current frame sees is
released at once and a hidden one keeps its texture for as long as that texture can be trusted.
The texture certainty $\kappa_{\fidx}(\cell)\in[0,1]$ grows with the number of frames that saw the
cell, saturating at two, and shrinks with the variance of the features those frames gave it.

\paragraph{The object}
The sculpt contains the cells observed occupied at least twice whose occupancy is above one half.
The fill is a memory that holds, for every stage-2 query, the cells of the last accepted frame
that saw it, and the anchor's cells where no frame did; fill cells that the record marks as free
are dropped.

\section{Results per category}
\label{suppsec:categories}

\Cref{supptab:ablation_dtc} gives the ablation of \cref{tab:ablation} on \dtc.

\begin{table}[t]
\centering\small
\caption{\textbf{Ablation on \dtc} (105 videos), the counterpart of \cref{tab:ablation}. \textsc{Architecture} adds the components one at a time; \textsc{Visibility source} keeps the full method and swaps the source of visibility, including random tokens. Values are means over the frames. $\fat{1}$ is measured on the whole scanned surface; jumps are pose jumps in \% of frames; rot.\ is the frame-to-frame rotation change in degrees; tex.\ is the texture consistency PSNR.}
\label{supptab:ablation_dtc}
\renewcommand{\arraystretch}{1.1}
\setlength{\tabcolsep}{3pt}
\begin{tabular}{@{\hspace{2pt}}c@{\hspace{7pt}} l ccccc@{}}
\toprule
 & & $\ciou\uparrow$ & $\fat{1}$$\uparrow$ & jumps$\,\downarrow$ & rot.\,$\downarrow$ & tex.$\,\uparrow$ \\
\midrule
\multirow{5}{*}{\rotatebox[origin=c]{90}{\footnotesize \textsc{Architecture}}} & \samthreed & $0.591$ & $55.7$ & $16.0$ & $24.8$ & $21.3$ \\
 & \quad + warm start & $0.906$ & $64.0$ & $7.7$ & $11.1$ & $23.8$ \\
 & \quad + partial forcing& $0.982$ & $62.1$ & $16.0$ & $17.1$ & $\mathbf{33.7}$ \\
 & + warm start \& partial forcing & $\mathbf{0.990}$ & $65.9$ & $7.7$ & $11.6$ & $30.3$ \\
 & + burn-in (\ours) & $\mathbf{0.990}$ & $\mathbf{67.2}$ & $\mathbf{7.5}$ & $\mathbf{11.0}$ & $30.3$ \\
\midrule
\multirow{4}{*}{\rotatebox[origin=c]{90}{\footnotesize \shortstack{\textsc{Visibility}\\\textsc{source}}}} & random tokens & $0.982$ & $66.6$ & $\mathbf{7.5}$ & $11.5$ & $28.9$ \\
 & \samthreed pose and ray cast & $\mathbf{0.990}$ & $67.0$ & $8.0$ & $11.3$ & $29.6$ \\
 & pseudo-labels and ray cast & $\mathbf{0.990}$ & $67.0$ & $8.9$ & $11.6$ & $30.0$ \\
 & probe (\ours) & $\mathbf{0.990}$ & $\mathbf{67.2}$ & $\mathbf{7.5}$ & $\mathbf{11.0}$ & $\mathbf{30.3}$ \\
\bottomrule
\end{tabular}
\end{table}

\Cref{supptab:main_full} gives the consistency of the online methods of \cref{tab:main} on both
datasets, with the accuracy of every frame.

\begin{table*}[t]
\centering\small
\caption{\textbf{Consistency and accuracy, all metrics.} The online methods of \cref{tab:baselines} on both datasets, with the accuracy of every frame. Mean over the frames of every video; flips and jumps in percent of frames, averaged over videos. $\ciou$ is the voxel IoU of consecutive frames, $\fat{1}$ and the Chamfer distance (CD, in cells) are against the reference cloud under one placement per video, rot.\ is the frame-to-frame rotation change in degrees with the true camera removed, scale is the drift from the video's mean in percent. Texture consistency compares consecutive meshes from fixed canonical views, texture accuracy compares renders with the photographs. Lift4D's prior ($^\ddagger$) is its warm start alone. On \cothreed the reference cloud covers the seen side only, so accuracy there ranks methods and is not an absolute error. Stream3D ($^\diamond$) outputs one object per chunk of frames, so its consistency (grey) compares consecutive chunks and is not directly comparable with the per-frame rows; flips cannot be measured at that spacing (N/A). Best per-frame row in bold.}
\label{supptab:main_full}
\renewcommand{\arraystretch}{1.12}
\setlength{\tabcolsep}{4pt}
\begin{tabular}{@{}l ccc cc cc cc cc@{}}
\toprule
 & \multicolumn{3}{c}{shape} & \multicolumn{2}{c}{flips\,/\,jumps (\% frames)} & \multicolumn{2}{c}{pose} & \multicolumn{2}{c}{texture consist.} & \multicolumn{2}{c}{texture accuracy} \\
\cmidrule(lr){2-4}\cmidrule(lr){5-6}\cmidrule(lr){7-8}\cmidrule(lr){9-10}\cmidrule(lr){11-12}
Method & $\ciou\uparrow$ & $\fat{1}$$\uparrow$ & CD$\downarrow$ & can.\,$\downarrow$ & pose\,$\downarrow$ & rot.\,$\downarrow$ & scale\,$\downarrow$ & PSNR$\uparrow$ & LPIPS$\downarrow$ & PSNR$\uparrow$ & LPIPS$\downarrow$ \\
\midrule
\multicolumn{12}{@{}l}{\textit{\dtc (105 videos, 22 categories)}}\\
\samthreed & $0.591$ & $55.7$ & $1.59$ & $5.5$ & $16.0$ & $24.8$ & $4.4$ & $21.3$ & $0.096$ & $14.4$ & $0.203$ \\
Lift4D's prior~\cite{litman2026lift4d}$^\ddagger$ & $0.906$ & $64.0$ & $1.22$ & $\mathbf{0.0}$ & $7.7$ & $11.1$ & $\mathbf{3.7}$ & $23.8$ & $0.060$ & $14.8$ & $0.189$ \\
Stream3D~\cite{zhou2026stream3d}$^\diamond$ & \textcolor{gray}{$0.782$} & $62.5$ & $1.46$ & N/A & N/A & \textcolor{gray}{$13.4$} & \textcolor{gray}{$2.7$} & \textcolor{gray}{$27.4$} & \textcolor{gray}{$0.054$} & $14.7$ & $0.187$ \\
\ours & $\mathbf{0.990}$ & $\mathbf{67.2}$ & $\mathbf{1.05}$ & $\mathbf{0.0}$ & $\mathbf{7.5}$ & $\mathbf{11.0}$ & $3.9$ & $\mathbf{30.3}$ & $\mathbf{0.023}$ & $\mathbf{15.0}$ & $\mathbf{0.179}$ \\
\midrule
\multicolumn{12}{@{}l}{\textit{\cothreed (500 videos, 50 categories)}}\\
\samthreed & $0.491$ & $44.3$ & $2.83$ & $1.5$ & $10.8$ & $45.6$ & $13.3$ & $18.8$ & $0.146$ & $13.5$ & $0.247$ \\
Lift4D's prior~\cite{litman2026lift4d}$^\ddagger$ & $0.922$ & $50.0$ & $2.19$ & $\mathbf{0.0}$ & $9.9$ & $29.1$ & $\mathbf{11.8}$ & $21.8$ & $0.091$ & $13.7$ & $0.241$ \\
Stream3D~\cite{zhou2026stream3d}$^\diamond$ & \textcolor{gray}{$0.786$} & $51.5$ & $2.24$ & N/A & N/A & \textcolor{gray}{$18.9$} & \textcolor{gray}{$5.0$} & \textcolor{gray}{$26.8$} & \textcolor{gray}{$0.072$} & $14.1$ & $0.232$ \\
\ours & $\mathbf{0.991}$ & $\mathbf{52.4}$ & $\mathbf{2.08}$ & $\mathbf{0.0}$ & $\mathbf{9.7}$ & $\mathbf{28.5}$ & $\mathbf{11.8}$ & $\mathbf{29.9}$ & $\mathbf{0.025}$ & $\mathbf{14.0}$ & $\mathbf{0.226}$ \\
\bottomrule
\end{tabular}
\end{table*}

\paragraph{Comparison with other methods}
The best single frame of \samthreed, an oracle selected with the ground truth, reaches a $\fat{1}$
of $76.3\%$, against $67.2\%$ for the mean frame of \ours, and MV-SAM3D, which fuses all frames
offline with external cameras and depth, reaches $70.6\%$. \ours is faster than running \samthreed
on every frame, $6.0$ against $8.4$ seconds per frame, because the warm start skips the first
fifth of every stage-1 trajectory.

\paragraph{Ablation}
The ablation on \dtc (\cref{supptab:ablation_dtc}) reads as the one on \cothreed. Partial forcing
alone makes the object consistent, with a consecutive agreement of $0.982$, but leaves the pose
where per-frame generation left it, at $16.0\%$ of pose jumps. With the warm start it reaches
$0.990$ and $7.7\%$, and a $\fat{1}$ of $65.9\%$, above either alone ($62.1\%$ and $64.0\%$). The
burn-in adds $1.3$ points of $\fat{1}$ and slightly lowers the pose jumps and the rotation change,
to $7.5\%$ and $11.0^\circ$. The source of visibility changes little in the full method: $67.0\%$
with a ray cast from \samthreed's own pose, $67.0\%$ with the offline pseudo-label pipeline and
$67.2\%$ with the probe, because the record's two-observation rule and the rejection of degenerate
frames absorb the errors of a weak source; the probe differs in what it requires. Random tokens
reach $66.6\%$ with a lower consecutive agreement ($0.982$) and texture consistency ($28.9$ against
$30.3$\,dB).

\paragraph{Main comparison}
On \dtc, LPIPS falls from $0.096$ for \perframe and $0.060$ for the \warmonly to $0.023$, and the
Chamfer distance from $1.59$ and $1.22$ to $1.05$ cells. \ours is ahead of \perframe on 92 of the
105 videos and of the \warmonly on 75, and on 418 and 326 of the 500 \cothreed videos. On the
surface that no camera observed the \warmonly and \ours are level, $55.2\%$ against $55.3\%$.

\Cref{tab:category} breaks the main results of \cref{tab:main}
down by category, for \perframe, the \warmonly and \ours, on four measures: consistency of shape,
accuracy, pose jumps and consistency of texture. The consistency gains are uniform: \ours has the
highest consecutive agreement and texture consistency in every category of both datasets. On
accuracy, \ours is ahead of the warm start in 19 of the 22 \dtc categories and 42 of the 50
\cothreed categories, and ahead of \perframe in 20 and 48. Pose jumps are where categories differ
most: they concentrate on a few near-symmetric categories, and there neither the warm start nor
\ours removes them.

\begin{table*}[p]
\centering\scriptsize
\caption{\textbf{Results per category} on \dtc (105 videos, 22 categories) and \cothreed (500 videos, 50 categories), mean over the videos of each category, $n$ videos each. \samthreed is run per frame; Lift4D's prior is its warm start alone. $\ciou$ is the voxel IoU of consecutive frames, $\fat{1}$ is against the whole scanned surface on \dtc and against the reference cloud on \cothreed, pose jumps are in percent of frames, and texture consistency is the PSNR of consecutive meshes in dB. The best of each group in bold.}
\label{tab:category}\label{tab:category_dtc}\label{tab:category_co3d}
\renewcommand{\arraystretch}{0.9}
\setlength{\tabcolsep}{4pt}
\begin{tabular}{@{}l c ccc ccc ccc ccc@{}}
\toprule
 & & \multicolumn{3}{c}{$\ciou\uparrow$} & \multicolumn{3}{c}{$\fat{1}$$\uparrow$} & \multicolumn{3}{c}{pose jumps\,$\downarrow$} & \multicolumn{3}{c}{texture PSNR\,$\uparrow$} \\
\cmidrule(lr){3-5}\cmidrule(lr){6-8}\cmidrule(lr){9-11}\cmidrule(lr){12-14}
Category & $n$ & \samthreed & \begin{tabular}[c]{@{}c@{}}Lift4D's\\prior\end{tabular} & \ours & \samthreed & \begin{tabular}[c]{@{}c@{}}Lift4D's\\prior\end{tabular} & \ours & \samthreed & \begin{tabular}[c]{@{}c@{}}Lift4D's\\prior\end{tabular} & \ours & \samthreed & \begin{tabular}[c]{@{}c@{}}Lift4D's\\prior\end{tabular} & \ours \\
\midrule
\multicolumn{14}{@{}l}{\textit{\dtc}}\\
\quad airplane & 5 & $0.60$ & $0.89$ & $\mathbf{0.99}$ & $61$ & $73$ & $\mathbf{74}$ & $5$ & $\mathbf{0}$ & $\mathbf{0}$ & $19.0$ & $20.6$ & $\mathbf{27.8}$ \\
\quad birdhouse & 9 & $0.53$ & $0.90$ & $\mathbf{0.99}$ & $50$ & $54$ & $\mathbf{56}$ & $27$ & $\mathbf{15}$ & $16$ & $18.7$ & $21.0$ & $\mathbf{28.4}$ \\
\quad bowl & 5 & $0.90$ & $0.99$ & $\mathbf{1.00}$ & $85$ & $\mathbf{86}$ & $85$ & $\mathbf{5}$ & $8$ & $14$ & $24.1$ & $25.9$ & $\mathbf{33.5}$ \\
\quad calculator & 1 & $0.42$ & $0.89$ & $\mathbf{0.99}$ & $43$ & $\mathbf{72}$ & $63$ & $9$ & $\mathbf{0}$ & $\mathbf{0}$ & $18.2$ & $22.5$ & $\mathbf{31.2}$ \\
\quad cast iron & 5 & $0.65$ & $0.96$ & $\mathbf{1.00}$ & $60$ & $78$ & $\mathbf{85}$ & $45$ & $30$ & $\mathbf{25}$ & $23.9$ & $27.5$ & $\mathbf{35.5}$ \\
\quad cup & 4 & $0.56$ & $0.96$ & $\mathbf{0.99}$ & $38$ & $63$ & $\mathbf{68}$ & $21$ & $\mathbf{1}$ & $2$ & $23.0$ & $27.0$ & $\mathbf{34.5}$ \\
\quad decorative box hex medium & 2 & $0.70$ & $\mathbf{1.00}$ & $\mathbf{1.00}$ & $75$ & $75$ & $\mathbf{82}$ & $\mathbf{0}$ & $\mathbf{0}$ & $\mathbf{0}$ & $22.7$ & $24.1$ & $\mathbf{36.1}$ \\
\quad figurine & 8 & $0.45$ & $0.82$ & $\mathbf{0.98}$ & $37$ & $39$ & $\mathbf{50}$ & $17$ & $\mathbf{0}$ & $8$ & $22.0$ & $24.4$ & $\mathbf{29.3}$ \\
\quad gargoyle & 5 & $0.45$ & $0.77$ & $\mathbf{0.97}$ & $42$ & $38$ & $\mathbf{44}$ & $\mathbf{0}$ & $17$ & $3$ & $23.7$ & $24.7$ & $\mathbf{29.9}$ \\
\quad gravestone & 1 & $0.34$ & $0.90$ & $\mathbf{0.98}$ & $27$ & $30$ & $\mathbf{41}$ & $\mathbf{6}$ & $23$ & $26$ & $20.5$ & $25.4$ & $\mathbf{30.7}$ \\
\quad hammer & 2 & $0.51$ & $0.88$ & $\mathbf{0.99}$ & $66$ & $75$ & $\mathbf{80}$ & $7$ & $\mathbf{0}$ & $1$ & $20.3$ & $24.2$ & $\mathbf{31.6}$ \\
\quad keyboard & 2 & $0.58$ & $0.89$ & $\mathbf{0.98}$ & $56$ & $60$ & $\mathbf{61}$ & $44$ & $\mathbf{0}$ & $11$ & $22.1$ & $24.1$ & $\mathbf{29.4}$ \\
\quad mallard fake duck & 8 & $0.56$ & $0.85$ & $\mathbf{0.98}$ & $49$ & $\mathbf{64}$ & $62$ & $1$ & $\mathbf{0}$ & $\mathbf{0}$ & $18.4$ & $20.5$ & $\mathbf{26.9}$ \\
\quad mouse & 2 & $0.61$ & $0.87$ & $\mathbf{0.98}$ & $55$ & $56$ & $\mathbf{59}$ & $11$ & $\mathbf{0}$ & $\mathbf{0}$ & $20.6$ & $23.4$ & $\mathbf{27.1}$ \\
\quad orb & 6 & $0.58$ & $0.95$ & $\mathbf{0.99}$ & $50$ & $61$ & $\mathbf{67}$ & $30$ & $\mathbf{7}$ & $10$ & $21.5$ & $24.8$ & $\mathbf{31.5}$ \\
\quad plate holder & 2 & $0.38$ & $0.97$ & $\mathbf{0.99}$ & $38$ & $49$ & $\mathbf{52}$ & $54$ & $49$ & $\mathbf{46}$ & $20.4$ & $25.1$ & $\mathbf{30.1}$ \\
\quad pottery & 5 & $0.53$ & $0.86$ & $\mathbf{0.98}$ & $\mathbf{56}$ & $54$ & $55$ & $21$ & $26$ & $\mathbf{18}$ & $20.6$ & $22.4$ & $\mathbf{30.1}$ \\
\quad shoes & 4 & $0.59$ & $0.88$ & $\mathbf{0.98}$ & $54$ & $53$ & $\mathbf{59}$ & $\mathbf{0}$ & $\mathbf{0}$ & $\mathbf{0}$ & $26.2$ & $27.6$ & $\mathbf{34.4}$ \\
\quad spoon & 5 & $0.69$ & $0.91$ & $\mathbf{0.99}$ & $78$ & $87$ & $\mathbf{89}$ & $9$ & $\mathbf{3}$ & $\mathbf{3}$ & $21.6$ & $24.0$ & $\mathbf{31.0}$ \\
\quad teapot & 14 & $0.60$ & $0.93$ & $\mathbf{0.99}$ & $54$ & $70$ & $\mathbf{73}$ & $10$ & $\mathbf{0}$ & $2$ & $22.0$ & $24.8$ & $\mathbf{30.2}$ \\
\quad vase & 8 & $0.77$ & $0.96$ & $\mathbf{1.00}$ & $73$ & $\mathbf{78}$ & $\mathbf{78}$ & $26$ & $\mathbf{12}$ & $17$ & $19.1$ & $21.1$ & $\mathbf{26.1}$ \\
\quad wooden box small & 2 & $0.57$ & $0.97$ & $\mathbf{1.00}$ & $71$ & $84$ & $\mathbf{90}$ & $\mathbf{0}$ & $\mathbf{0}$ & $\mathbf{0}$ & $23.0$ & $27.3$ & $\mathbf{37.5}$ \\
\midrule
\multicolumn{14}{@{}l}{\textit{\cothreed}}\\
\quad backpack & 10 & $0.38$ & $0.86$ & $\mathbf{0.98}$ & $34$ & $38$ & $\mathbf{41}$ & $\mathbf{20}$ & $21$ & $25$ & $19.4$ & $22.3$ & $\mathbf{28.7}$ \\
\quad ball & 10 & $0.74$ & $0.99$ & $\mathbf{1.00}$ & $67$ & $67$ & $\mathbf{70}$ & $2$ & $3$ & $\mathbf{0}$ & $19.8$ & $22.5$ & $\mathbf{33.3}$ \\
\quad banana & 10 & $0.43$ & $0.92$ & $\mathbf{0.99}$ & $43$ & $55$ & $\mathbf{57}$ & $15$ & $12$ & $\mathbf{11}$ & $18.7$ & $21.5$ & $\mathbf{29.1}$ \\
\quad baseballbat & 10 & $0.56$ & $0.92$ & $\mathbf{0.99}$ & $54$ & $58$ & $\mathbf{67}$ & $1$ & $3$ & $\mathbf{0}$ & $19.0$ & $22.5$ & $\mathbf{31.4}$ \\
\quad baseballglove & 10 & $0.39$ & $0.86$ & $\mathbf{0.98}$ & $29$ & $35$ & $\mathbf{36}$ & $5$ & $\mathbf{3}$ & $4$ & $18.9$ & $21.8$ & $\mathbf{29.0}$ \\
\quad bench & 10 & $0.47$ & $0.92$ & $\mathbf{0.99}$ & $39$ & $\mathbf{49}$ & $45$ & $\mathbf{21}$ & $24$ & $22$ & $18.6$ & $22.0$ & $\mathbf{30.7}$ \\
\quad bicycle & 10 & $0.53$ & $0.80$ & $\mathbf{0.98}$ & $32$ & $32$ & $\mathbf{34}$ & $5$ & $7$ & $\mathbf{1}$ & $15.8$ & $18.0$ & $\mathbf{23.0}$ \\
\quad book & 10 & $0.47$ & $0.98$ & $\mathbf{1.00}$ & $24$ & $\mathbf{25}$ & $24$ & $\mathbf{10}$ & $14$ & $12$ & $15.6$ & $17.3$ & $\mathbf{26.5}$ \\
\quad bottle & 10 & $0.63$ & $0.97$ & $\mathbf{1.00}$ & $61$ & $62$ & $\mathbf{64}$ & $24$ & $\mathbf{13}$ & $19$ & $22.3$ & $24.7$ & $\mathbf{31.8}$ \\
\quad bowl & 10 & $0.77$ & $0.99$ & $\mathbf{1.00}$ & $62$ & $\mathbf{67}$ & $\mathbf{67}$ & $17$ & $17$ & $\mathbf{16}$ & $22.6$ & $26.4$ & $\mathbf{34.5}$ \\
\quad broccoli & 10 & $0.35$ & $0.88$ & $\mathbf{0.98}$ & $27$ & $35$ & $\mathbf{36}$ & $\mathbf{0}$ & $\mathbf{0}$ & $\mathbf{0}$ & $19.1$ & $22.7$ & $\mathbf{31.1}$ \\
\quad cake & 10 & $0.49$ & $0.95$ & $\mathbf{0.99}$ & $44$ & $45$ & $\mathbf{48}$ & $5$ & $6$ & $\mathbf{0}$ & $19.4$ & $21.8$ & $\mathbf{31.3}$ \\
\quad car & 10 & $0.50$ & $0.93$ & $\mathbf{0.99}$ & $48$ & $\mathbf{53}$ & $\mathbf{53}$ & $5$ & $\mathbf{2}$ & $\mathbf{2}$ & $16.6$ & $19.3$ & $\mathbf{26.4}$ \\
\quad carrot & 10 & $0.50$ & $0.94$ & $\mathbf{0.99}$ & $57$ & $62$ & $\mathbf{69}$ & $\mathbf{0}$ & $\mathbf{0}$ & $\mathbf{0}$ & $21.8$ & $24.5$ & $\mathbf{32.8}$ \\
\quad cellphone & 10 & $0.58$ & $0.97$ & $\mathbf{0.99}$ & $54$ & $62$ & $\mathbf{67}$ & $2$ & $4$ & $\mathbf{1}$ & $18.3$ & $21.3$ & $\mathbf{32.0}$ \\
\quad chair & 10 & $0.43$ & $0.90$ & $\mathbf{0.99}$ & $36$ & $41$ & $\mathbf{43}$ & $3$ & $1$ & $\mathbf{0}$ & $18.4$ & $21.5$ & $\mathbf{29.3}$ \\
\quad couch & 10 & $0.46$ & $0.90$ & $\mathbf{0.99}$ & $40$ & $44$ & $\mathbf{46}$ & $\mathbf{1}$ & $5$ & $4$ & $22.3$ & $24.7$ & $\mathbf{34.1}$ \\
\quad cup & 10 & $0.63$ & $0.98$ & $\mathbf{1.00}$ & $47$ & $\mathbf{53}$ & $51$ & $\mathbf{5}$ & $14$ & $14$ & $20.8$ & $24.5$ & $\mathbf{34.4}$ \\
\quad donut & 10 & $0.55$ & $0.91$ & $\mathbf{0.99}$ & $49$ & $51$ & $\mathbf{56}$ & $16$ & $\mathbf{7}$ & $9$ & $19.0$ & $20.9$ & $\mathbf{29.3}$ \\
\quad frisbee & 10 & $0.59$ & $0.98$ & $\mathbf{1.00}$ & $58$ & $66$ & $\mathbf{70}$ & $13$ & $\mathbf{5}$ & $\mathbf{5}$ & $17.9$ & $20.3$ & $\mathbf{31.5}$ \\
\quad hairdryer & 10 & $0.25$ & $0.88$ & $\mathbf{0.98}$ & $28$ & $44$ & $\mathbf{45}$ & $\mathbf{0}$ & $\mathbf{0}$ & $\mathbf{0}$ & $16.5$ & $21.4$ & $\mathbf{26.2}$ \\
\quad handbag & 10 & $0.36$ & $0.87$ & $\mathbf{0.99}$ & $35$ & $37$ & $\mathbf{38}$ & $27$ & $28$ & $\mathbf{21}$ & $16.9$ & $19.8$ & $\mathbf{26.3}$ \\
\quad hotdog & 10 & $0.49$ & $0.95$ & $\mathbf{1.00}$ & $35$ & $\mathbf{43}$ & $42$ & $\mathbf{3}$ & $\mathbf{3}$ & $\mathbf{3}$ & $21.6$ & $25.2$ & $\mathbf{35.8}$ \\
\quad hydrant & 10 & $0.57$ & $0.94$ & $\mathbf{0.99}$ & $56$ & $66$ & $\mathbf{72}$ & $18$ & $14$ & $\mathbf{9}$ & $20.7$ & $23.5$ & $\mathbf{29.1}$ \\
\quad keyboard & 10 & $0.60$ & $0.90$ & $\mathbf{0.99}$ & $57$ & $62$ & $\mathbf{69}$ & $\mathbf{25}$ & $29$ & $26$ & $20.0$ & $22.6$ & $\mathbf{28.9}$ \\
\quad kite & 10 & $0.31$ & $0.92$ & $\mathbf{0.99}$ & $32$ & $40$ & $\mathbf{47}$ & $\mathbf{0}$ & $\mathbf{0}$ & $\mathbf{0}$ & $13.9$ & $16.9$ & $\mathbf{26.6}$ \\
\quad laptop & 10 & $0.43$ & $0.98$ & $\mathbf{1.00}$ & $45$ & $58$ & $\mathbf{59}$ & $13$ & $5$ & $\mathbf{4}$ & $19.9$ & $23.1$ & $\mathbf{34.2}$ \\
\quad microwave & 10 & $0.42$ & $0.95$ & $\mathbf{0.99}$ & $37$ & $49$ & $\mathbf{51}$ & $\mathbf{11}$ & $19$ & $21$ & $18.7$ & $21.4$ & $\mathbf{30.2}$ \\
\quad motorcycle & 10 & $0.53$ & $0.81$ & $\mathbf{0.97}$ & $54$ & $56$ & $\mathbf{58}$ & $\mathbf{2}$ & $\mathbf{2}$ & $3$ & $17.9$ & $19.4$ & $\mathbf{24.6}$ \\
\quad mouse & 10 & $0.56$ & $0.92$ & $\mathbf{0.99}$ & $53$ & $53$ & $\mathbf{55}$ & $7$ & $\mathbf{3}$ & $7$ & $20.1$ & $22.7$ & $\mathbf{31.3}$ \\
\quad orange & 10 & $0.52$ & $0.98$ & $\mathbf{1.00}$ & $60$ & $67$ & $\mathbf{69}$ & $5$ & $\mathbf{0}$ & $6$ & $23.5$ & $26.1$ & $\mathbf{37.9}$ \\
\quad parkingmeter & 10 & $0.50$ & $0.92$ & $\mathbf{0.99}$ & $50$ & $54$ & $\mathbf{55}$ & $18$ & $13$ & $\mathbf{10}$ & $17.8$ & $20.4$ & $\mathbf{27.6}$ \\
\quad pizza & 10 & $0.55$ & $0.88$ & $\mathbf{0.99}$ & $44$ & $43$ & $\mathbf{48}$ & $13$ & $\mathbf{3}$ & $5$ & $15.8$ & $18.2$ & $\mathbf{24.8}$ \\
\quad plant & 10 & $0.40$ & $0.92$ & $\mathbf{0.99}$ & $38$ & $\mathbf{44}$ & $42$ & $21$ & $18$ & $\mathbf{14}$ & $18.0$ & $23.0$ & $\mathbf{28.4}$ \\
\quad remote & 10 & $0.49$ & $0.91$ & $\mathbf{0.99}$ & $52$ & $55$ & $\mathbf{59}$ & $22$ & $\mathbf{18}$ & $\mathbf{18}$ & $16.8$ & $19.5$ & $\mathbf{27.0}$ \\
\quad sandwich & 10 & $0.42$ & $0.92$ & $\mathbf{0.99}$ & $28$ & $33$ & $\mathbf{35}$ & $7$ & $\mathbf{4}$ & $\mathbf{4}$ & $17.4$ & $21.3$ & $\mathbf{30.6}$ \\
\quad skateboard & 10 & $0.53$ & $0.94$ & $\mathbf{0.99}$ & $49$ & $\mathbf{58}$ & $\mathbf{58}$ & $27$ & $23$ & $\mathbf{22}$ & $18.9$ & $21.9$ & $\mathbf{32.1}$ \\
\quad stopsign & 10 & $0.57$ & $0.91$ & $\mathbf{1.00}$ & $53$ & $51$ & $\mathbf{63}$ & $\mathbf{3}$ & $8$ & $14$ & $16.5$ & $18.4$ & $\mathbf{28.9}$ \\
\quad suitcase & 10 & $0.47$ & $0.92$ & $\mathbf{0.99}$ & $44$ & $50$ & $\mathbf{52}$ & $\mathbf{24}$ & $25$ & $28$ & $21.7$ & $23.8$ & $\mathbf{29.9}$ \\
\quad teddybear & 10 & $0.42$ & $0.87$ & $\mathbf{0.98}$ & $36$ & $39$ & $\mathbf{48}$ & $\mathbf{0}$ & $\mathbf{0}$ & $\mathbf{0}$ & $20.4$ & $23.5$ & $\mathbf{29.1}$ \\
\quad toaster & 10 & $0.45$ & $0.95$ & $\mathbf{0.99}$ & $43$ & $\mathbf{52}$ & $46$ & $26$ & $\mathbf{22}$ & $28$ & $17.5$ & $21.8$ & $\mathbf{30.0}$ \\
\quad toilet & 10 & $0.49$ & $0.96$ & $\mathbf{0.99}$ & $47$ & $\mathbf{51}$ & $\mathbf{51}$ & $6$ & $\mathbf{3}$ & $\mathbf{3}$ & $20.9$ & $26.1$ & $\mathbf{30.5}$ \\
\quad toybus & 10 & $0.44$ & $0.90$ & $\mathbf{0.99}$ & $43$ & $52$ & $\mathbf{57}$ & $9$ & $10$ & $\mathbf{8}$ & $15.6$ & $19.2$ & $\mathbf{27.1}$ \\
\quad toyplane & 10 & $0.41$ & $0.86$ & $\mathbf{0.98}$ & $45$ & $53$ & $\mathbf{55}$ & $\mathbf{6}$ & $7$ & $9$ & $15.5$ & $18.9$ & $\mathbf{24.9}$ \\
\quad toytrain & 10 & $0.38$ & $0.90$ & $\mathbf{0.98}$ & $41$ & $50$ & $\mathbf{54}$ & $10$ & $1$ & $\mathbf{0}$ & $14.8$ & $19.4$ & $\mathbf{26.9}$ \\
\quad toytruck & 10 & $0.42$ & $0.85$ & $\mathbf{0.98}$ & $48$ & $54$ & $\mathbf{58}$ & $8$ & $\mathbf{1}$ & $6$ & $15.9$ & $19.4$ & $\mathbf{26.9}$ \\
\quad tv & 10 & $0.31$ & $0.95$ & $\mathbf{0.99}$ & $27$ & $37$ & $\mathbf{41}$ & $\mathbf{11}$ & $19$ & $18$ & $20.6$ & $24.3$ & $\mathbf{34.2}$ \\
\quad umbrella & 10 & $0.50$ & $0.94$ & $\mathbf{1.00}$ & $36$ & $57$ & $\mathbf{60}$ & $\mathbf{15}$ & $20$ & $17$ & $19.0$ & $21.2$ & $\mathbf{32.0}$ \\
\quad vase & 10 & $0.64$ & $0.98$ & $\mathbf{1.00}$ & $65$ & $64$ & $\mathbf{66}$ & $17$ & $\mathbf{8}$ & $12$ & $20.4$ & $22.4$ & $\mathbf{30.0}$ \\
\quad wineglass & 10 & $0.56$ & $0.98$ & $\mathbf{1.00}$ & $22$ & $\mathbf{23}$ & $20$ & $\mathbf{23}$ & $31$ & $25$ & $22.6$ & $24.4$ & $\mathbf{33.5}$ \\
\bottomrule
\end{tabular}
\end{table*}

\section{The object and its observed part over the video}
\label{suppsec:accumulation}

\begin{figure*}[t]
\centering
\includegraphics[width=0.49\linewidth]{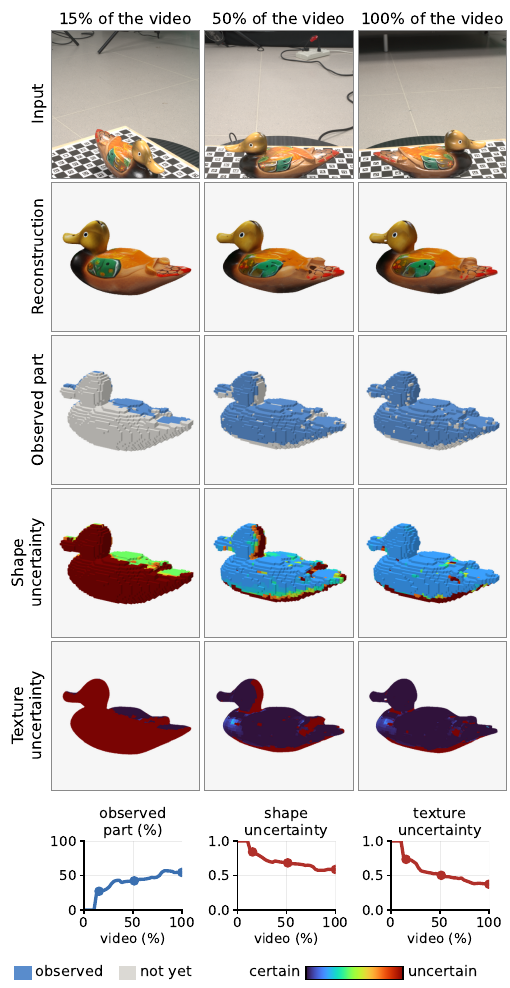}\hfill
\includegraphics[width=0.49\linewidth]{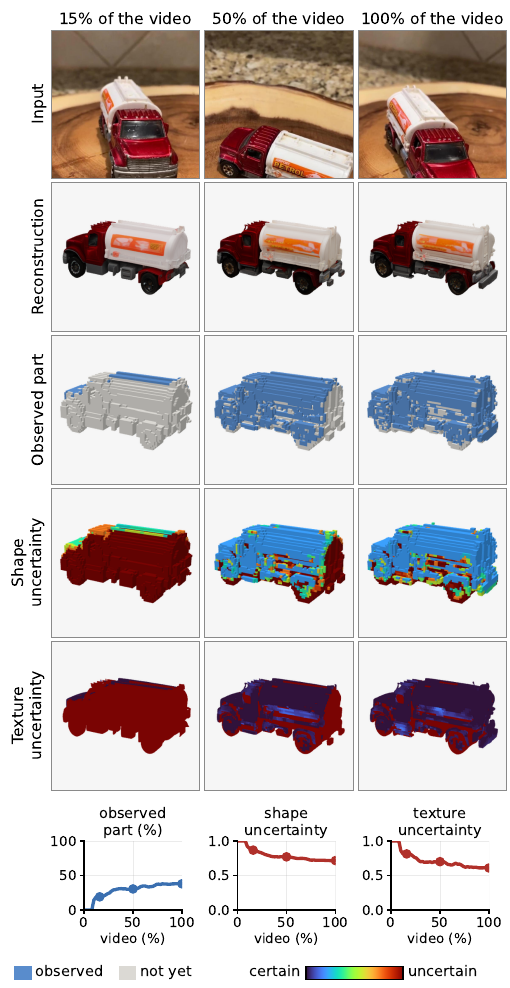}
\caption{\textbf{The object and its observed part over a video}, for a \dtc video (left) and a
\cothreed video (right), at $15\%$, $50\%$ and $100\%$ of the video and drawn from one fixed
canonical viewpoint. The observed part colours the cells of the frame's shape that the evidence
record holds as observed; the two uncertainty rows colour the shape by the uncertainty of the
record after that frame and the mesh by that of the texture record. The curves give, over the
whole video, the share of the shape that is observed and the mean of each uncertainty, with a dot
at the three frames shown. For display, each cell of the uncertainty maps shows the median over its
$3^3$ neighbourhood.}
\label{fig:supp_overview}
\end{figure*}

The evidence record makes explicit, at every frame, how much of the object the video has
established. \Cref{fig:supp_overview} follows two videos. For each it shows, shortly after the
burn-in, at the middle and at the end of the video, the input, the reconstruction that \ours returns, the part of that
reconstruction which the record holds as observed, and two maps of uncertainty, with their course
over the whole video below. The observed part is made of the cells of the frame's shape that were
observed occupied at least twice. The shape uncertainty of a cell is
$4\,\occprob{\fidx}{\cell}\,(1-\occprob{\fidx}{\cell})$, the scaled variance of its occupancy: it
is one for a cell that no frame has observed and falls as frames observe the cell and agree. The
texture uncertainty is one minus the texture certainty $\kappa_{\fidx}(\cell)$ of
\cref{suppsec:forcing}.

Three observations hold on both videos. First, the reconstruction is complete from the start and
barely changes afterwards, since the generator fills what has not been seen; what changes over the
video is how much of it rests on an observation. Second, the observed part grows as the camera
moves around the object, from $27\%$ of the cells at $15\%$ of the video to $54\%$ at the end on
the mallard, and from $19\%$ to $38\%$ on the toy truck. Third, both uncertainties fall
accordingly, the mean texture uncertainty from $0.73$ to $0.37$ on the mallard and from $0.81$ to
$0.61$ on the toy truck, and what remains uncertain at the end is what the video never showed,
such as the underside of the mallard. No other method we compare with provides such a map.

\section{Flow-time convention}
\label{suppsec:flowtime}

Stage~1 rescales its step schedule, so its sampling times are not uniform: with the rescaling
factor of 3 used throughout, step $\step$ of 25 sits at
$\ft=\frac{\step/\nsteps}{1+2(1-\step/\nsteps)}$, which places step 14 at $\ft=0.298$ and step 16
at $\ft=0.372$. Stage~2 samples uniformly, $\ft=\step/\nsteps$. Classifier-free guidance evaluates
the conditional pass first within every step, and that is the pass the probe reads. We quote flow
times, not step indices, since the former are comparable across the two stages.

\section{Additional results and visualisations}
\label{suppsec:additional}

\paragraph{Website}
The supplementary material contains a website (\texttt{index.html}) with videos of what the
figures below show as stills: the reconstruction of every frame by \perframe, the prior of Lift4D
and \ours, the pose over the video, the observed part and the uncertainty maps of
\cref{suppsec:accumulation}, the probe against a ray cast, and failure cases.

\begin{figure*}[t]
\centering
\includegraphics[width=0.72\linewidth]{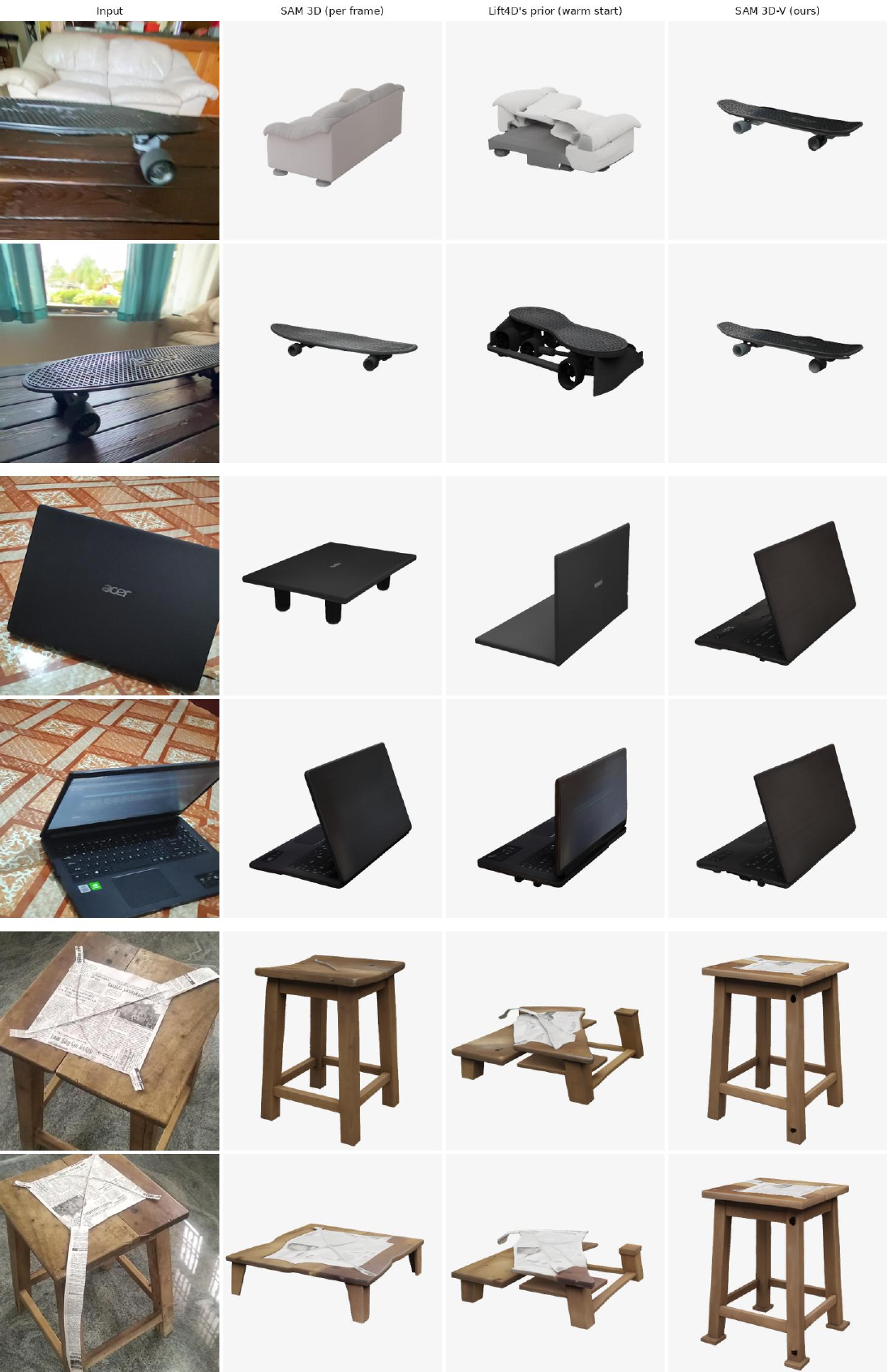}
\caption{\textbf{Qualitative comparison} on three \cothreed videos, two frames each, a half and
five sixths into the video. Every mesh is drawn in the generator's canonical space from
one fixed viewpoint, with the estimated pose removed.}
\label{fig:supp_qualitative}
\end{figure*}

\paragraph{Qualitative comparison}
\Cref{fig:supp_qualitative} compares the three methods on three \cothreed videos, with every mesh
drawn from one fixed canonical viewpoint, so that any change between the rows of a video is a
change of the reconstruction. \perframe reconstructs another object when a view is ambiguous: the
skateboard seen from below becomes a sofa, the closed laptop a table, and the stool seen from above
a low table. The prior of Lift4D follows the previous frame but still drifts: its skateboard
changes shape between the two frames shown, and its stool collapses. \ours keeps the object that
the earlier frames observed.

\begin{figure*}[t]
\centering
\includegraphics[width=0.85\linewidth]{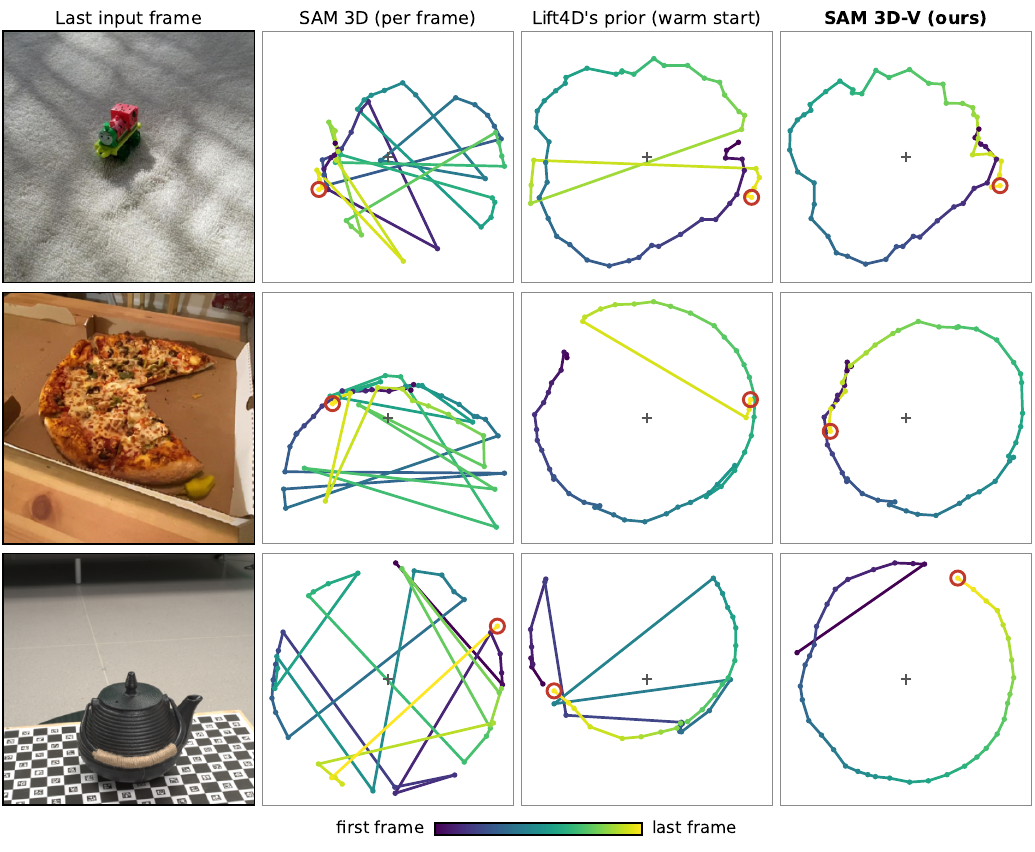}
\caption{\textbf{Pose over the video}, two \cothreed videos and one \dtc video. Each plot shows the
side from which the camera views the object in every frame, according to the estimated pose and
in the object's own frame, drawn on the plane of the path and coloured by time; the circle marks
the last frame, shown on the left. A steady pose traces a smooth arc around the object (cross).}
\label{fig:supp_pose}
\end{figure*}

\paragraph{Pose trajectories}
\Cref{fig:supp_pose} shows the pose over three videos. A frame's pose places the object in the
camera, and its inverse gives the side from which the camera views the object, expressed in the
object's own frame. Over a video that circles the object, a steady pose traces a smooth arc, and a
pose jump or a flip of the canonical orientation is a leap across the plot. \perframe leaps in a
quarter to a third of the frames of these videos, the \warmonly removes most of the leaps, and
\ours, which never holds the pose, removes the remaining ones on the two \cothreed videos and all
but one on the \dtc video. These videos are chosen to show the effect; on average the pose of \ours
is on par with that of the \warmonly (\cref{supptab:main_full}). The supplementary website shows
the trajectories as the videos play.

\begin{figure*}[t]
\centering
\includegraphics[width=0.8\linewidth]{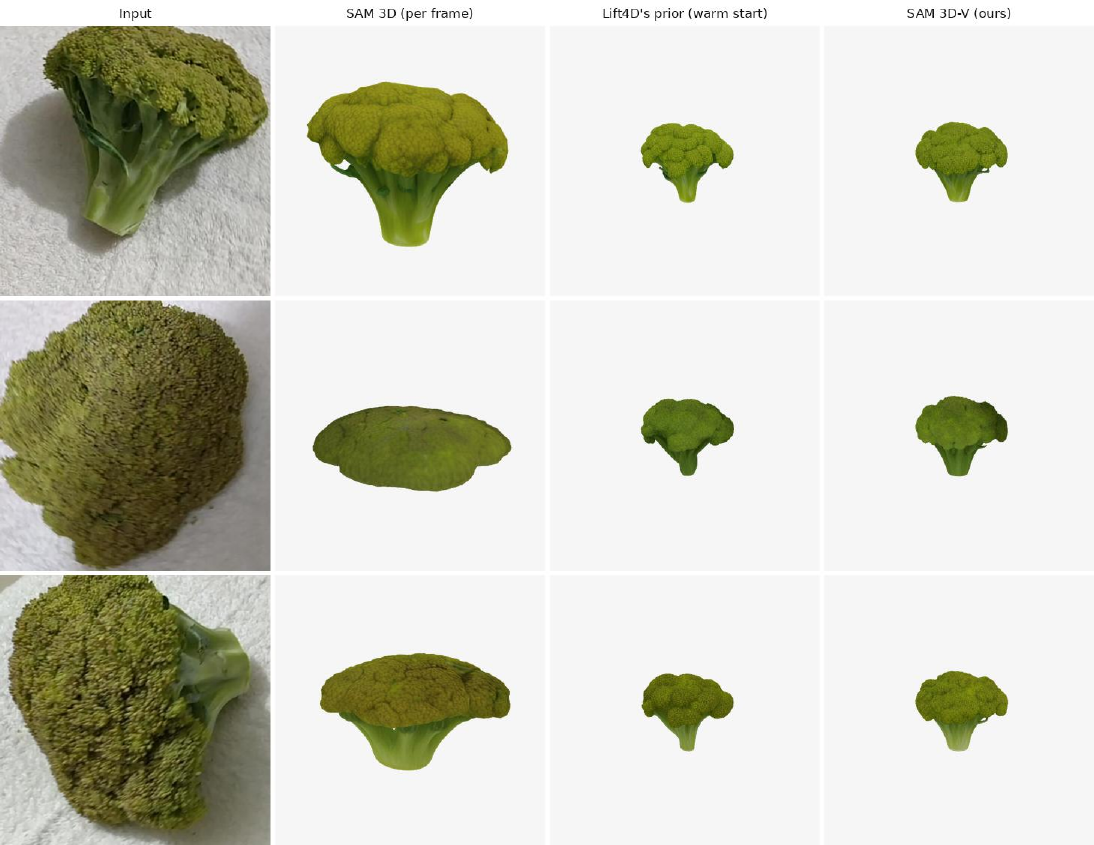}
\caption{\textbf{Failure case: rejected frames.} A \cothreed video on which 45\% of all frames are
rejected as degenerate. \ours keeps the shape of its initialized size.}
\label{fig:supp_failure_rejected}
\end{figure*}

\begin{figure*}[t]
\centering
\includegraphics[width=0.8\linewidth]{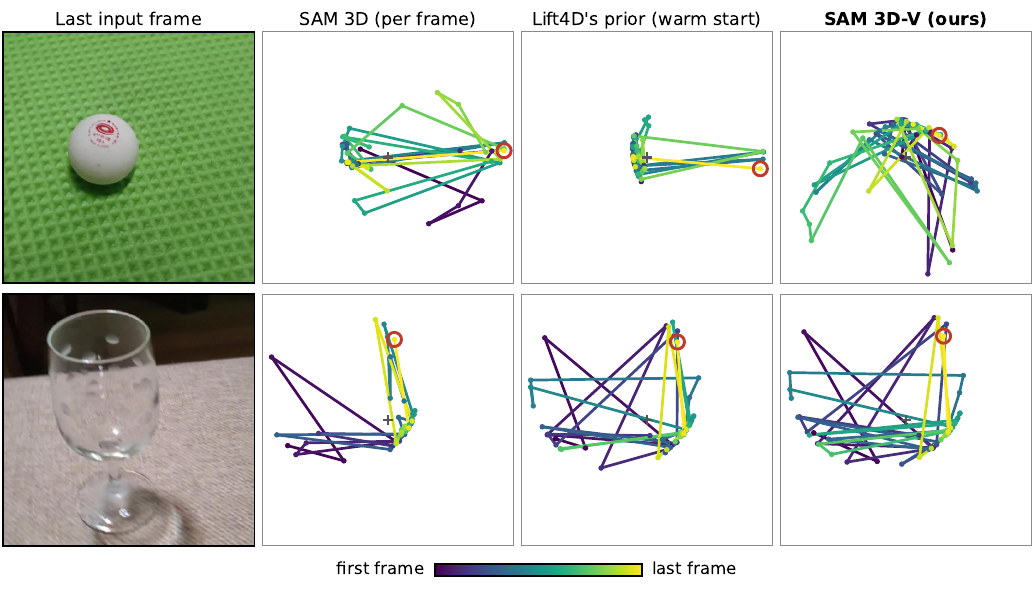}
\caption{\textbf{Failure case: symmetric objects.} Pose over two \cothreed videos, drawn as in
\cref{fig:supp_pose}. No method traces a smooth arc.}
\label{fig:supp_failure_pose}
\end{figure*}

\paragraph{Failure cases}
The first is the rejection of degenerate frames.
On the video of \cref{fig:supp_failure_rejected}, \samthreed reconstructs the object at different
size in many frames, 45\% of the frames are rejected as degenerates, and the record does not receives evidence for these frames:
\ours stays at the small shape while the input might changes. The second concerns symmetric objects. A
steady shape steadies the rotation from frame to frame, but it does not decide which way a
symmetric object faces: on the ball and the wine glass of \cref{fig:supp_failure_pose}, the pose
of every method, \ours included, falls.

\section*{Reproducibility statement}

The analysis of \samthreed on video and its metrics are described in \cref{sec:analysis}, with their exact definitions in \cref{suppsec:diagnostics}.
Our method is described in \cref{sec:method}, with the visibility labels, the probe and its training in \cref{suppsec:labels,suppsec:probe} and the hyperparameters of partial forcing in \cref{suppsec:forcing}.
The datasets, evaluation protocols and baselines are detailed in \cref{sec:exp_setup,suppsec:protocols,suppsec:lift4d}.
We made the utmost effort to report every hyperparameter in the manuscript and the supplementary material, so that the results can be reproduced.
Additionally, the complete code, including data processing, metrics implementation and probe weights, will be hosted on \href{https://github.com/GenIntel/SAM3D-V}{\faGithub~\texttt{github.com/GenIntel/SAM3D-V}}.

\end{document}